\documentclass[10pt,twocolumn,letterpaper]{article}

\usepackage{cvpr}              
\definecolor{cvprblue}{rgb}{0.21,0.49,0.74}
\usepackage[pagebackref,breaklinks,colorlinks,allcolors=cvprblue]{hyperref}

\def\confName{CVPR}
\def\confYear{2027}

\title{\texttt{CookLab}: Benchmarking Multimodal Perception of Evolving Physical and Chemical Processes}

\author{%
Yanbaihui Liu\textsuperscript{*}\\
Duke University\\
{\ttfamily\small yanbaihui.liu@duke.edu}
\and
Zhuorui Jiang\textsuperscript{*}\\
Duke University\\
{\ttfamily\small Zhuorui.jiang@duke.edu}
\and
Boyuan Chen\\
Duke University\\
{\ttfamily\small boyuan.chen@duke.edu}
}

\begin{document}

\twocolumn[{%
    \maketitle
    \vspace{-30pt}
    \begin{center}
        {\small\ttfamily\bfseries\href{https://generalroboticslab.com/CookLab}{https://generalroboticslab.com/CookLab}}\\[0.9em]
        \includegraphics[width=\textwidth]{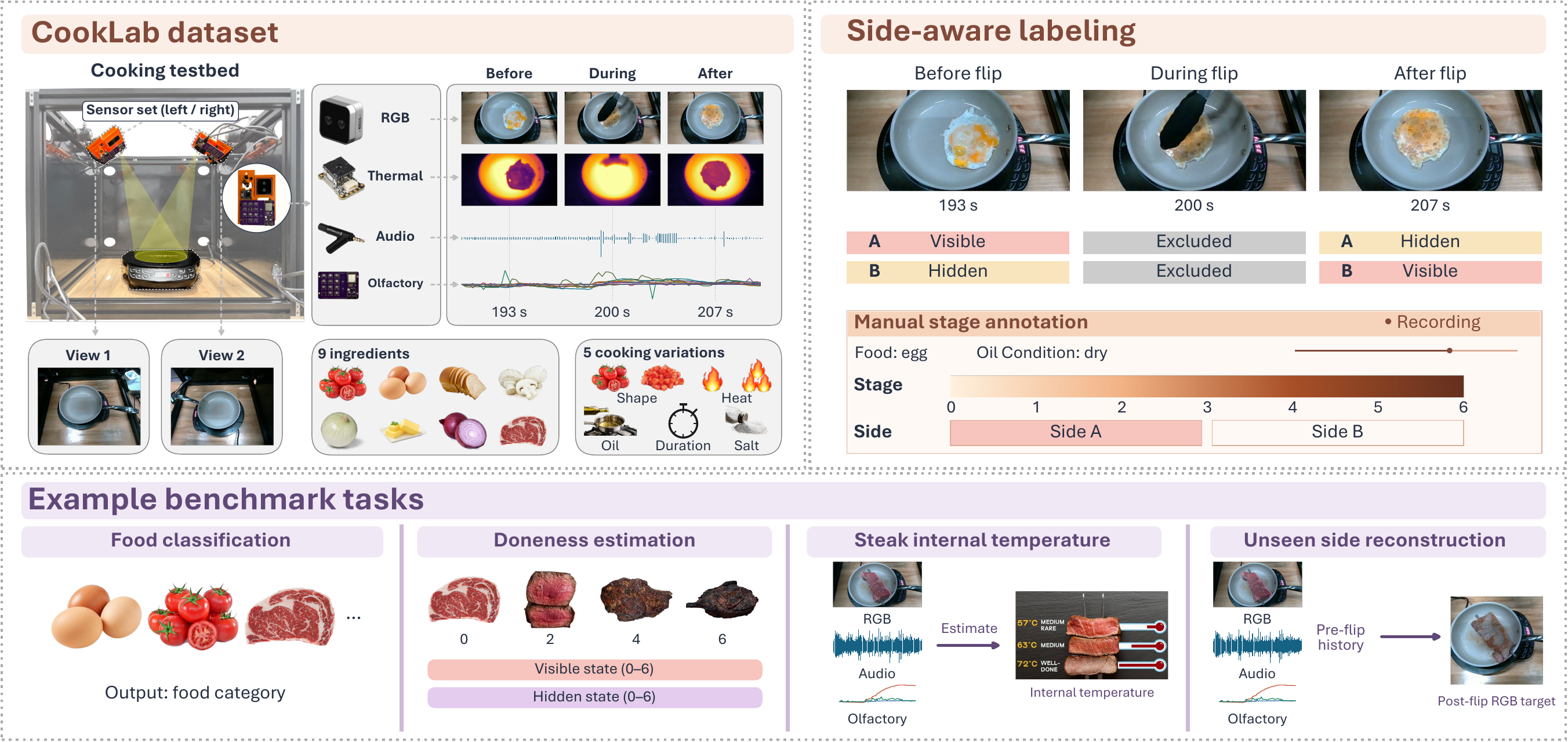}
        \captionof{figure}{\textbf{Overview of CookLab.} Tabletop data collection, sampled data, annotations, and supported tasks and evaluations.}
        \label{fig:cooklab-overview}
    \end{center}
}]

{\renewcommand{\thefootnote}{\fnsymbol{footnote}}%
\footnotetext[1]{These authors contributed equally.}}

\begin{abstract}

Understanding evolving physical and chemical processes is essential for applications in food manufacturing, biomanufacturing, and materials science. Yet their underlying states are often only partially observable, requiring information from multiple sensory modalities. Existing multimodal benchmarks largely focus on visual, language, and acoustic observations, with limited coverage of olfactory sensing and continuous process evolution. We introduce \texttt{CookLab}, a dataset and benchmark for multimodal perception of evolving physical and chemical processes. Using cooking as a controlled experimental setting, \texttt{CookLab} provides 26.86 hours of synchronized visual, thermal, acoustic, olfactory, humidity, and temperature measurements across nine food categories and varied conditions. We establish benchmark tasks spanning food recognition, visible- and hidden-state estimation, cross-modal prediction, hidden-surface generation, internal-temperature estimation, and temporal state tracking across repeated flips. Our experiments showed that combining visual, acoustic, and olfactory sensing reduced visible- and hidden-state estimation errors by 23.7\% and 11.6\%, respectively, compared with vision alone. Furthermore, surface-specific memory reduced hidden-state error between flips by 17.5\%, highlighting the importance of tracking physical states across changing visibility. The benchmark also revealed challenges in learning beyond temporal priors, adapting sensory fusion across process stages, and predicting physically meaningful hidden states. \texttt{CookLab} establishes an accessible testbed for developing multimodal models that perceive and track evolving processes under partial observability.
\end{abstract}
\section{Introduction}
\label{sec:intro}

Understanding how physical and chemical processes evolve is central to many scientific and industrial applications, from bio-manufacturing and food production to materials processing. These processes often involve simultaneous changes in temperature, structure, moisture, and chemical composition, each revealing different aspects of the underlying system. Cooking provides a familiar everyday example, where heating changes food appearance, texture, and moisture distribution while releasing volatile aroma compounds~\cite{wang2023dynamic}. Understanding such processes requires interpreting these complementary observations over time, including when important states remain hidden from direct observation.

Recent advances in computer vision and multimodal learning have enabled increasingly powerful representations of objects, actions, and environments~\cite{changpinyo2021conceptual12m,miech2019howto100m,radford2021clip}. Multimodal datasets have expanded learning to acoustic signals, physical interactions, and robotic perception~\cite{chen2020vggsound,girdhar2023imagebind,grauman2024egoexo4d,gao2023objectfolder,liu2025wildfusion}. However, most existing datasets emphasize visual, language, and acoustic observations, with limited coverage of olfactory sensing. Furthermore, benchmarks centered on object recognition or activity understanding provide limited opportunities to study continuous physical and chemical changes, cross-modal relationships, and partially observable states. Addressing these challenges requires synchronized multimodal recordings, repeated experiments, and measurable state annotations. Collecting such data in biology, chemistry, and materials science often requires specialized infrastructure and domain expertise~\cite{canty2025science,volk2024performance}. Hence, accessible benchmarks for studying multimodal perception of dynamic physical and chemical processes remain limited.

We use cooking as an accessible experimental setting to address this gap. 
Cooking produces visual, acoustic, thermal, and olfactory signals that reflect different aspects of physical and chemical changes. It also provides a natural setting for partial observability, as the surface in contact with cookware is often hidden from view. Repeated experiments across ingredients and cooking conditions allow systematic evaluation of different sensory modalities and prediction tasks.

We introduce \textbf{\texttt{CookLab}}, a dataset and benchmark for multimodal perception of evolving physical and chemical processes (Fig.~\ref{fig:cooklab-overview}). \texttt{CookLab} contains 26.86 hours of synchronized RGB, thermal, acoustic, olfactory, and environmental measurements across nine food categories and varied cooking conditions. 
We provide cooking-progress annotations and track physical surfaces across flips, supporting visible- and hidden-state estimation with approximate retrospective supervision.

Building on this dataset, we establish a suite of benchmark tasks spanning food recognition, visible- and hidden-surface state estimation, cross-modal olfactory signal prediction, hidden-surface appearance and property prediction, and internal-temperature estimation. We evaluate unimodal and multimodal baselines across process stages, observation histories, sensor configurations, and visual occlusion conditions. Combining visual, acoustic, and olfactory sensing reduces visible- and hidden-state estimation errors by 23.7\% and 11.6\%, respectively, compared with vision alone. The results also reveal task-dependent modality contributions, competitive temporal baselines, and challenges in predicting hidden states and maintaining performance under degraded observations.

We envision \texttt{CookLab} as a shared benchmark for advancing multimodal perception of dynamic physical and chemical processes, with potential relevance to laboratory automation, manufacturing, and AI for science. Our contributions are summarized as follows:
\begin{itemize}
    \item \textbf{A multimodal dataset of evolving physical and chemical processes.} We introduce 26.86 hours of synchronized visual, thermal, acoustic, olfactory, and environmental measurements across nine food categories and varied cooking conditions, with annotations of visible and hidden surface states.
    \item \textbf{A benchmark for process understanding.} We establish tasks and evaluation protocols for food recognition, visible- and hidden-state estimation, cross-modal olfactory signal prediction, hidden surface appearance generation, and internal-temperature estimation.
    \item \textbf{A systematic multimodal evaluation.} We characterize modality contributions across process stages, temporal contexts, sensing configurations, and visual occlusion, identifying challenges for future research.
\end{itemize}

\section{Related Work}
\label{sec:RelatedWork}

\begin{table*}[t]
\setlength{\abovecaptionskip}{1pt}
\centering
\footnotesize
\caption{\textbf{Dataset comparison for activity and evolving-state perception.}}
\label{tab:dataset_comparison_scale}
\setlength{\tabcolsep}{1.1pt}
\renewcommand{\arraystretch}{0.8}
\begin{tabular*}{\textwidth}{@{\extracolsep{\fill}}llrcccccllll@{}}
\toprule
 & \multicolumn{2}{c}{Scale} & \multicolumn{6}{c}{Sensor streams} & & \multicolumn{2}{c}{Supervision} \\
\cmidrule(lr){2-3}\cmidrule(lr){4-9}\cmidrule(lr){11-12}
Dataset & Size & Hours & RGB & Audio & Olfactory & Thermal & T/H & Other & Coverage & Target & Hidden \\
\midrule
EPIC-KITCHENS-100~\cite{damen2022epickitchens} & 700 videos & 100 & $\checkmark$ & $\checkmark$ & - & - & - & - & Continuous & Actions & - \\
ActionSense~\cite{delpreto2022actionsense} & 10 people & 13.0 & $\checkmark$ & $\checkmark$ & - & - & - & Wearables & Continuous & Actions & - \\
Chop \& Learn~\cite{saini2023chop} & 1.3K videos & - & $\checkmark$ & - & - & - & - & - & Continuous & Cut styles & - \\
ChangeIt~\cite{soucek2022change} & 34.4K videos & 2,642 & $\checkmark$ & - & - & - & - & - & Video clips & Initial/end & - \\
HowToChange~\cite{xue2024statechanges} & 5.4K eval. clips & 62.5 & $\checkmark$ & - & - & - & - & - & Video clips & State phases & - \\
TriModal Ripeness~\cite{unnikrishnan2026multimodal} & 5.3K images & - & $\checkmark$ & - & $\checkmark$ & $\checkmark$ & - & - & Intermittent & Spoilage & - \\
Rainbow trout~\cite{bolanos2026trout} & 820 images & - & $\checkmark$ & - & $\checkmark$ & - & $\checkmark$ & - & Intermittent & Freshness & TVC by day \\
\midrule
\textbf{CookLab (ours)} & 290 sessions & 26.86 & $\checkmark$ & $\checkmark$ & $\checkmark$ & $\checkmark$ & $\checkmark$ & Internal temp. & Continuous & Progress & Surface, temp. \\
\bottomrule
\end{tabular*}
\par\smallskip
\begin{minipage}{\textwidth}
\end{minipage}
\vspace{-6pt}
\end{table*}

\paragraph{Multimodal datasets and benchmarks.}
Existing multimodal benchmarks evaluate learning and fusion across diverse tasks and sensory modalities~\cite{liang2021multibench,xue2026multibenchplus,liang2024hemm}, including robustness to missing observations~\cite{ma2022missing}. However, most benchmarks focus on visual, language, and acoustic signals, with limited coverage of olfactory sensing. Recent datasets incorporate snapshots of chemical sensing for object recognition and food-quality monitoring~\cite{ozguroglu2025smell,bolanos2026trout}. Table~\ref{tab:dataset_comparison_scale} compares related datasets in terms of scale, sensing modalities, temporal coverage, and supervision. \texttt{CookLab} extends this direction to continuous physical and chemical processes, supporting evaluation across process stages, sensing configurations, and prediction tasks.

\paragraph{Cooking activities and object-state understanding.}
Kitchen datasets capture cooking activities through egocentric action recordings, annotated sound events, and wearable multisensor measurements~\cite{damen2022epickitchens,huh2025epicsounds, delpreto2022actionsense}. Other benchmarks study object-state changes, state-modifying actions, and evolving appearances~\cite{soucek2022change,xue2024statechanges,saini2023chop,yu2023vscos}. Cooking-specific studies recognize heat-induced food-state changes from visual observations~\cite{kanazawa2024heat} and boiling stages from acoustic signals~\cite{tabacchi2013statistical}. 
Unlike benchmarks centered on activity recognition or directly observable state changes, \texttt{CookLab} supports estimation of both visible and hidden cooking states from synchronized multimodal observations.

\paragraph{Olfactory sensing for process monitoring.}
Olfactory sensing uses responses to volatile compounds and their mixtures for gas detection, identification, and source localization~\cite{liu2025scensory,narkhede2021gas}. In food monitoring, electronic noses have been used to recognize grilled-chicken cooking states~\cite{fedorov2021cooking}, cookie doneness~\cite{rivai2024cookies}, and cooking stages in smart ovens~\cite{yu2026oven}. These studies primarily address recognition for specific foods or appliances. \texttt{CookLab} introduces a broader benchmark for evaluating olfactory sensing alongside visual, thermal, humidity, and acoustic observations, including visible- and hidden-state estimation, cross-modal signal prediction, and robustness under changing observation conditions.
\section{Dataset}
\label{sec:dataset}

\texttt{CookLab} captures evolving cooking processes through synchronized visual, thermal, acoustic, olfactory, humidity, and temperature measurements. The dataset includes food identities, cooking-state annotations, and manipulation events that support multiple process perception and prediction tasks.

\subsection{Data Collection Platform}
\label{sec:dataset_platform}

Our data collection platform uses aluminum frames and acrylic walls to support the sensors. Two identical sensor suites observe the cookware from different viewpoints (Fig.~\ref{fig:cooklab-overview}). Each suite includes an RGB camera (RealSense D405), a microphone (Dayton iMM-6), a thermal camera (FLIR Lepton 3.5), an 11-channel volatile organic compounds (VOC) sensor array, and an air temperature and humidity sensor (SHT31). The RGB and thermal cameras record food appearance and surface-temperature patterns, while the microphone captures cooking sounds. The sensor array records responses to airborne cooking emissions. Its nominal targets include organic compounds such as ethanol and formaldehyde, inorganic gases such as hydrogen and carbon monoxide, and mixtures including smoke. Channel specifications are provided in Appendix~\ref{sec:sensor_specs}.

For internal-temperature measurements, two wireless food thermometer probes are inserted into the center of the steak, with their mean reading used as the prediction target. These measurements are distinct from thermal-camera observations and environmental temperature readings.

All sensor streams are timestamped using a shared Robot Operating System (ROS) system clock, and annotation times are expressed relative to the start of each recording. This allows us to match multimodal observation windows with the corresponding cooking-state labels (Section~\ref{sec:benchmark}).

\subsection{Cooking Scenarios and Dataset Statistics}
\label{sec:dataset_statistics}

\begin{figure}[t]
    \centering
    \includegraphics[width=0.8\linewidth]{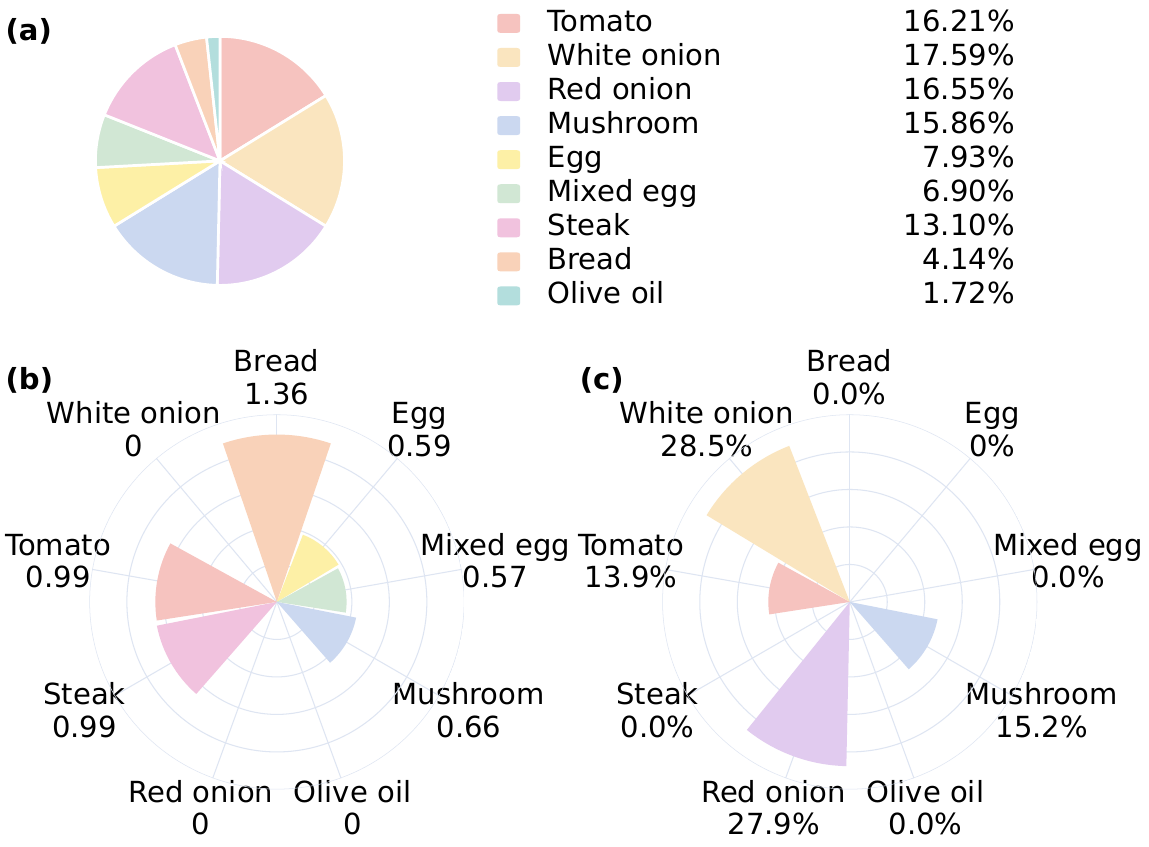}
    \caption{\textbf{Food categories and cooking actions.} (a) Recording distribution across nine food categories. (b) Flip frequency in events per minute of labeled time. (c) Stir-fry time as a percentage of labeled time.}
    \label{fig:run-distribution}
    \vspace{-5pt}
\end{figure}

\texttt{CookLab} contains 290 cooking recordings spanning approximately 26.86 hours, with individual runs lasting 3.5--9.2 minutes. The dataset covers nine food categories: bread, egg, mixed egg, steak, mushroom, tomato, white onion, red onion, and olive oil. The olive oil also provides baseline conditions. Figure~\ref{fig:run-distribution} shows the distribution across food categories. 

We vary heating temperature, cooking duration, food shape, oil use, and seasoning to capture different cooking conditions. For bread, egg, steak, mushroom, and tomato, we separately annotate the cooking progress of both physical surfaces. We annotate flipping and stir-frying events to characterize cooking manipulations. We quantify these actions using flip frequency (number of flips per minute) and stir-fry proportion (percentage of labeled time spent stir-frying). Figure~\ref{fig:run-distribution} summarizes flip frequency and stir-fry proportion across food categories.

\subsection{Annotation Protocol}
\label{sec:dataset_annotations}

\noindent\textbf{Cooking-state annotations.} We annotate cooking progress using food-specific stage definitions as provided in Appendix~\ref{sec:dataset_details}. One annotator assigns stage scores, and a second verifies all annotations for two-sided foods and 20\% for the remaining categories. Disagreements are resolved by averaging scores on the original scale, and incorrect timestamps are corrected. We rescale the verified scores to a common 0--6 continuous range using each food's predefined maximum stage. For example, steak uses an original 0--5 range and olive oil an original 0--4 range, so their scores are multiplied by 1.2 and 1.5, respectively. The scores represent relative cooking progress under food-specific criteria. 

To obtain continuous state labels, we apply piecewise linear interpolation between the initial zero state at food entry and subsequent stage-change annotations. For a physical surface, let $(t_i,s_i)$ denote a valid annotation node, where $t_i$ is its time and $s_i$ is the scaled state score. Between adjacent nodes, the interpolated state is $s(t)=s_i+\frac{t-t_i}{t_{i+1}-t_i}(s_{i+1}-s_i)$ for $t_i\leq t\leq t_{i+1}$.
Only annotations that change the stage value form new interpolation nodes. Repeated same-stage annotations are retained for traceability but do not constrain interpolation. State supervision is restricted to valid intervals between nodes, without extrapolation beyond the trajectory. Surfaces without enough valid nodes do not receive continuous state labels. This procedure provides approximate continuous progress labels between discrete observations.

\noindent\textbf{Visible and hidden surface tracking.} For foods with two distinguishable surfaces, we maintain a separate state trajectory for each physical side throughout each recording. Flipping changes which side is visible, while surface identity and accumulated cooking progress are preserved across flips. This allows a previously hidden surface to be observed and annotated when exposed, and its state to be tracked through subsequent cooking intervals. Foods without distinguishable sides retain a single overall state trajectory.

We construct visible- and hidden-state labels by combining these trajectories with flip-event annotations. Both surfaces are initialized at state zero upon food entry. Intervals with ambiguous visibility, overlapping flips, or invalid labels are excluded. Hidden-state labels are reconstructed retrospectively from observed stages, interpolation, and flip correspondence, providing approximate supervision when a surface is occluded. 

For hidden-surface RGB prediction, we pair pre-flip observations with a post-flip image showing the newly exposed surface. Since the food may continue cooking, deform, or move during flipping, the post-flip image only serves as a proxy for its earlier hidden appearance.

\subsection{Dataset Splits and Evaluation Integrity}
\label{sec:dataset_splits}

We split the dataset by complete cooking recordings, assigning all sensor views, observation windows, and flip events from the same recording to a single split. This prevents overlap between training and evaluation recordings. Food recognition uses 200/41/49 recordings for training/validation/testing, visible-state estimation uses 198/41/49, and hidden-state estimation uses 88/18/23. Each task follows these assignments, with differences arising from label and sensor availability. Hidden-surface appearance prediction uses recordings with eligible flip pairs, whereas internal-temperature estimation uses steak recordings with the two probe measurements. All normalization statistics are computed from training data, and hyperparameters and checkpoints are selected using the validation set.

\section{Benchmark Tasks and Evaluation}
\label{sec:benchmark}

\texttt{CookLab} benchmarks food recognition, state estimation, cross-modal prediction, and temporal reasoning under varying sensing configurations, observation histories, and visual observability conditions.

\subsection{Benchmark Tasks}
\label{sec:benchmark_tasks}

\noindent\textbf{Process perception.}
Food recognition predicts ingredient category, whereas visible- and hidden-surface state estimation predict cooking progress on the corresponding physical surfaces. State targets use the continuous 0--6 scale defined in Section~\ref{sec:dataset_annotations}. We evaluate all seven combinations of RGB, audio, and olfactory measurements.

\noindent\textbf{Cross-modal and hidden-property prediction.} Olfactory signal reconstruction uses visible side RGB, audio, or both to predict the mean response of the 11 channels over the final second of an observation window, yielding a vector in $\mathbb{R}^{11}$. Targets undergo startup baseline correction and training-set channel standardization.

Internal-temperature estimation predicts the mean of two simultaneous probe readings within steak samples at the endpoint of the observation window. We compare the same seven modality combinations, excluding probe histories, elapsed time, and environmental temperature and humidity from the inputs.

Hidden-surface RGB prediction uses pre-flip observations to generate the appearance of the previously occluded surface after it becomes visible. The post-flip image provides approximate supervision because heating, deformation, and movement may occur during flipping. Task details are in Appendix~\ref{sec:benchmark_details}.

\noindent\textbf{Temporal state tracking.} Beyond short observation windows, we evaluate whether retaining the entire cooking history of each physical surface improves state estimation across repeated flips. These experiments compare independent observations, shared temporal memory, and surface-specific memory, testing how models use previously observed states when surfaces become hidden.

\subsection{Baseline Models}
\label{sec:benchmark_models}

\noindent\textbf{State and temperature estimation.} We use frozen DINOv2~\cite{oquab2023dinov2} and BEATs~\cite{chen2023beats} encoders for RGB and audio, respectively. A GRU aggregates visual features over time and a two-layer Transformer~\cite{vaswani2017attention} encodes olfactory-sensor responses. Projected 128-dimensional modality features enter a task-specific multilayer head, with zero-filled slots for absent modalities. Each modality combination is trained separately. Training uses AdamW, balanced sampling, and validation-based early stopping. Appendix~\ref{sec:benchmark_details} specifies training budgets and learning-rate selection. 
Internal-temperature estimation follows the same regression setup.

\noindent\textbf{Temporal memory.} For tracking cooking progress across flips, we compare models without memory, with shared memory, and with separate memories for the two physical surfaces. We also evaluate models initialized from the most recently observed surface and stage (Last-init), and models that repeatedly use this information to predict state corrections (Last-residual). All variants use matched RGB, audio, and olfactory inputs, with annotated timing and visibility information. Stage inputs are either frozen-model predictions or ground-truth annotations, with the latter serving as privileged references. Implementation details are provided in Appendix~\ref{sec:surface_memory_details}.

\noindent\textbf{Cross-modal reconstruction and generation.} For olfactory signal reconstruction, we compare direct regression, principal-component prediction, autoencoder-based methods with frozen or fine-tuned decoders, masked Transformers, and conditional diffusion~\cite{ho2020ddpm}. Reconstruction from measured olfactory signals provides a separate reference.

For hidden-surface appearance prediction, we evaluate a conditional U-Net~\cite{ronneberger2015unet} and Stable Diffusion~1.5~\cite{rombach2022latent} adapted with LoRA~\cite{hu2021lora}. Copying the visible image provides a simple baseline, while target-image autoencoder reconstruction serves as a separate reference with access to the target.

\subsection{Evaluation Protocol}
\label{sec:benchmark_protocol}

\noindent\textbf{General settings.} All tasks use recording-level splits, training-only normalization, and validation-based model selection (Section~\ref{sec:dataset_splits}). We report accuracy and macro-F1 for recognition, mean absolute error (MAE) and root mean square error (RMSE) for state and temperature estimation, and MAE in standardized sensor-response units for olfactory input reconstruction.

Learned models report means and standard deviations across three seeds. Accuracy weights recordings equally, while state errors additionally balance food categories. Paired 95\% intervals use 5,000 food-stratified recording-bootstrap draws and condition on selected models, excluding full retraining and selection uncertainty. Appendix~\ref{sec:benchmark_details} specifies aggregation, optimization, and training budgets.

\noindent\textbf{Image generation.} We measure pixel MAE, SSIM~\cite{wang2004ssim}, and LPIPS~\cite{zhang2018lpips} over pan and food regions. Frozen RGB-only recognition and cooking-state estimation models evaluate generated and real target images against human annotations on held-out test recordings to evaluate the properties captured by the predicted images. Stochastic models generate eight fixed samples. Pixel errors are averaged across samples. State errors are reported for individual samples and after averaging their predictions. Post-flip image evaluation remains separate from pre-flip hidden-state regression.

\noindent\textbf{Controlled comparisons.} Primary models use three-second observation windows. We evaluate temporal context using independently trained models with 1, 3, 5, 10, and 20 seconds of history, and input-delay tests that shift observations earlier while keeping targets fixed. Environmental controls compare models with and without olfactory input after including ambient temperature and humidity. Olfactory-channel contributions are evaluated through single-channel and leave-one-channel-out training.

We also compare individual and joint sensor units, prediction averaging, and robustness to synthetic visual occlusion or camera unavailability. Occlusion experiments use models trained on unmasked inputs, with audio and olfactory measurements retained. These comparisons characterize the contributions and limitations of different sensing modalities and fusion strategies.

\begin{table}[t]
\setlength{\abovecaptionskip}{1pt}
\centering
\scriptsize
\renewcommand{\arraystretch}{0.95}
\caption{\textbf{Perception results and environmental controls.} Checkmarks mark inputs, with olfactory inputs in red. T/H denotes ambient temperature and humidity. Three-seed means appear above gray $\pm$ standard deviations.}
\label{tab:perception_results}
\setlength{\tabcolsep}{3pt}
\begin{tabular*}{\columnwidth}{@{\extracolsep{\fill}}ccccrrr@{}}\toprule
RGB & Audio & Olfactory & T/H & \shortstack{Visible\\MAE $\downarrow$} & \shortstack{Hidden\\MAE $\downarrow$} & \shortstack{Food acc.\\(\%) $\uparrow$}\\\midrule
$\checkmark$  &    &    &    &  $0.514$  &  $0.534$  &  $99.895$ \\[-2pt]
 & & & & {\scriptsize\color{black!60}$\pm 0.020$} & {\scriptsize\color{black!60}$\pm 0.030$} & {\scriptsize\color{black!60}$\pm 0.068$} \\[1pt]
  &  $\checkmark$  &    &    &  $0.612$  &  $0.784$  &  $58.587$ \\[-2pt]
 & & & & {\scriptsize\color{black!60}$\pm 0.005$} & {\scriptsize\color{black!60}$\pm 0.011$} & {\scriptsize\color{black!60}$\pm 0.582$} \\[1pt]
  &    &  {\color[rgb]{0.85,0.18,0.02}$\checkmark$}  &    &  $0.579$  &  $0.602$  &  $65.557$ \\[-2pt]
 & & & & {\scriptsize\color{black!60}$\pm 0.031$} & {\scriptsize\color{black!60}$\pm 0.019$} & {\scriptsize\color{black!60}$\pm 1.676$} \\[1pt]
$\checkmark$  &  $\checkmark$  &    &    &  $0.427$  &  $0.488$  &  $99.950$ \\[-2pt]
 & & & & {\scriptsize\color{black!60}$\pm 0.015$} & {\scriptsize\color{black!60}$\pm 0.026$} & {\scriptsize\color{black!60}$\pm 0.031$} \\[1pt]
$\checkmark$  &    &  {\color[rgb]{0.85,0.18,0.02}$\checkmark$}  &    &  $0.439$  &  $0.491$  &  $99.920$ \\[-2pt]
 & & & & {\scriptsize\color{black!60}$\pm 0.005$} & {\scriptsize\color{black!60}$\pm 0.016$} & {\scriptsize\color{black!60}$\pm 0.095$} \\[1pt]
  &  $\checkmark$  &  {\color[rgb]{0.85,0.18,0.02}$\checkmark$}  &    &  $0.505$  &  $0.575$  &  $74.329$ \\[-2pt]
 & & & & {\scriptsize\color{black!60}$\pm 0.005$} & {\scriptsize\color{black!60}$\pm 0.045$} & {\scriptsize\color{black!60}$\pm 1.443$} \\[1pt]
$\checkmark$  &  $\checkmark$  &  {\color[rgb]{0.85,0.18,0.02}$\checkmark$}  &    &  $0.392$  &  $0.472$  &  $99.940$ \\[-2pt]
 & & & & {\scriptsize\color{black!60}$\pm 0.007$} & {\scriptsize\color{black!60}$\pm 0.037$} & {\scriptsize\color{black!60}$\pm 0.006$} \\[1pt]
\midrule
\multicolumn{7}{l}{\textit{Environmental controls}}\\
  &    &    &  $\checkmark$  &  $0.604$  &  $0.731$  &  $32.453$ \\[-2pt]
 & & & & {\scriptsize\color{black!60}$\pm 0.012$} & {\scriptsize\color{black!60}$\pm 0.013$} & {\scriptsize\color{black!60}$\pm 0.497$} \\[1pt]
  &    &  {\color[rgb]{0.85,0.18,0.02}$\checkmark$}  &  $\checkmark$  &  $0.508$  &  $0.594$  &  $68.022$ \\[-2pt]
 & & & & {\scriptsize\color{black!60}$\pm 0.003$} & {\scriptsize\color{black!60}$\pm 0.047$} & {\scriptsize\color{black!60}$\pm 2.436$} \\[1pt]
$\checkmark$  &  $\checkmark$  &    &  $\checkmark$  &  $0.378$  &  $0.471$  &  $99.937$ \\[-2pt]
 & & & & {\scriptsize\color{black!60}$\pm 0.006$} & {\scriptsize\color{black!60}$\pm 0.011$} & {\scriptsize\color{black!60}$\pm 0.014$} \\[1pt]
$\checkmark$  &  $\checkmark$  &  {\color[rgb]{0.85,0.18,0.02}$\checkmark$}  &  $\checkmark$  &  $\mathbf{0.367}$  &  $\mathbf{0.459}$  &  $\mathbf{99.968}$ \\[-2pt]
 & & & & {\scriptsize\color{black!60}$\pm 0.006$} & {\scriptsize\color{black!60}$\pm 0.011$} & {\scriptsize\color{black!60}$\pm 0.013$} \\[1pt]
\bottomrule\end{tabular*}
\vspace{-1pt}
\end{table}

\section{Benchmark Results}
\label{sec:results}

\subsection{Recognizing Food Is Easier Than Understanding Its State}

We first examined how different sensing modalities contribute to food recognition and cooking-state estimation (Table~\ref{tab:perception_results}). RGB alone achieved 99.895\% recognition accuracy, indicating that food identity was readily captured by visual observations. In contrast, cooking-state estimation benefited more from complementary sensing. Combining RGB, audio, and olfactory reduced visible- and hidden-state MAE from 0.514 and 0.534 to 0.392 and 0.472, respectively, corresponding to improvements of 23.7\% and 11.6\% over RGB alone. This contrast highlighted the additional value of complementary sensing for understanding ongoing changes beyond recognizing food identity.

The contribution of olfactory sensing was less uniform. Adding olfactory to RGB and audio reduced visible-state MAE by 0.035 (95\% CI [0.017, 0.054]), while the smaller hidden-state improvement of 0.016 had an interval spanning zero. After including environmental temperature and humidity, the additional olfactory improvements were 0.010 and 0.012 for visible and hidden states, with both intervals crossing zero. These findings suggested that some predictive information in olfactory responses overlapped with environmental measurements. Visual encoder choice also affected performance, with CLIP achieving lower visible-state error and DINOv2 lower hidden-state error (Appendix~\ref{sec:extended_results}). These results motivated future methods that distinguish complementary sensory information from shared environmental cues and adapt their representations to different prediction targets.

\subsection{Temporal Priors and Olfactory Correspondence}
\label{sec:gas_alignment}

\noindent\textbf{The challenge of learning beyond temporal priors.} Cooking progress follows predictable temporal patterns, raising the question of whether models truly inferred process states or primarily learned typical cooking trajectories. We evaluated simple temporal and contextual baselines (Table~\ref{tab:context_baselines}). An elapsed-time predictor achieved visible- and hidden-state MAE of 0.492 and 0.602, while RGB+Audio+Olfactory reduced these errors to 0.392 and 0.472. The visible-state improvement was 0.101 (95\% CI [0.007, 0.192]), and the multimodal model also outperformed a linear baseline using the same sensory inputs by 0.060 (95\% CI [0.035, 0.086]). Therefore, complementary modalities help infer underlying process states.

Combining ground-truth food identity with elapsed time achieved MAE of 0.414 and 0.473, nearly matching the multimodal model on hidden-state estimation. Although this reference used privileged food information, its strong performance revealed how much cooking progress could be explained by simple contextual priors. This finding identified an important challenge for process-understanding benchmarks to distinguish state inference from predictions based on typical temporal progression. Though multimodal fusion without either cue still achieved lower or comparable errors, the temporal prior should serve as an important baseline and reference. Baseline definitions and full results are in Appendices~\ref{sec:benchmark_details} and~\ref{sec:extended_results}.

\begin{table}[t]
\setlength{\abovecaptionskip}{1pt}
\centering
\footnotesize
\renewcommand{\arraystretch}{0.85}
\caption{\textbf{Context and sensor baselines.} Priors and linear models are deterministic, while Full reports a three-seed mean. $\dagger$ indicates privileged food identity.}
\label{tab:context_baselines}
\setlength{\tabcolsep}{5pt}
\begin{tabular}{lrr}\toprule
Predictor & Visible & Hidden\\\midrule
Training-set median & 0.972 & 1.073\\
Elapsed-time spline & 0.492 & 0.602\\
Food + time spline$^\dagger$ & 0.414 & 0.473\\
Linear RGB+Audio+Olfactory & 0.452 & 0.558\\
Full RGB+Audio+Olfactory & \textbf{0.392} & \textbf{0.472}\\\bottomrule
\end{tabular}
\end{table}

\begin{table}[!htbp]
\captionsetup{skip=1pt}
\centering
\footnotesize
\renewcommand{\arraystretch}{0.9}
\caption{\textbf{Effect of olfactory misalignment.} MAE increases relative to each group's aligned control, with paired 95\% recording-bootstrap intervals. Positive values favor aligned observations.}
\label{tab:gas_alignment}
\setlength{\tabcolsep}{3pt}
\begin{tabular}{@{}lcc@{}}\toprule
Olfactory replacement & Visible $\Delta$MAE & Hidden $\Delta$MAE\\\midrule
\multicolumn{3}{l}{\textit{Fixed-model evaluation}}\\
Same recording & \begin{tabular}[c]{@{}c@{}}$+0.189$\\{\footnotesize\color{black!60}$[0.150,\,0.227]$}\end{tabular} & \begin{tabular}[c]{@{}c@{}}$+0.183$\\{\footnotesize\color{black!60}$[0.140,\,0.225]$}\end{tabular}\\
Same food, other recording & \begin{tabular}[c]{@{}c@{}}$+0.153$\\{\footnotesize\color{black!60}$[0.129,\,0.177]$}\end{tabular} & \begin{tabular}[c]{@{}c@{}}$+0.143$\\{\footnotesize\color{black!60}$[0.120,\,0.168]$}\end{tabular}\\\midrule
\multicolumn{3}{l}{\textit{Retraining under each pairing}}\\
Same recording & \begin{tabular}[c]{@{}c@{}}$+0.036$\\{\footnotesize\color{black!60}$[0.017,\,0.054]$}\end{tabular} & \begin{tabular}[c]{@{}c@{}}$+0.026$\\{\footnotesize\color{black!60}$[0.005,\,0.049]$}\end{tabular}\\
Same food, other recording & \begin{tabular}[c]{@{}c@{}}$+0.032$\\{\footnotesize\color{black!60}$[0.010,\,0.054]$}\end{tabular} & \begin{tabular}[c]{@{}c@{}}$+0.025$\\{\footnotesize\color{black!60}$[0.004,\,0.045]$}\end{tabular}\\\bottomrule
\end{tabular}
\end{table}

\noindent\textbf{Olfactory sensing captures time-varying process information.}
While olfactory signals can reflect food identity and cooking conditions, it remains unclear whether they reveal how the underlying process evolves. We investigated this by testing whether temporally aligned olfactory observations provide additional predictive value beyond signals from other moments or recordings of the same food. Specifically, we replaced olfactory windows with observations from the same recording at least 60 seconds apart or from another recording of the same food.

Both replacements substantially increased state-estimation errors in fixed models (Table~\ref{tab:gas_alignment}) while food accuracy remained near 99.94\%. Even after retraining with mismatched olfactory observations, correctly aligned inputs reduced visible-state MAE by 0.036 and 0.032, and hidden-state MAE by 0.026 and 0.025, respectively. All four paired confidence intervals were positive. These results established that temporal correspondence in olfactory measurements contributed useful predictive information beyond food identity alone.

\subsection{Sensory Contributions Across Stages and Time}
\begin{figure*}[t]
\centering\includegraphics[width=0.85\textwidth]{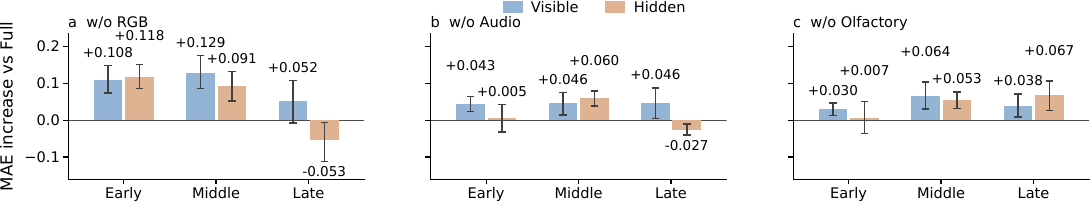}
\caption{\textbf{Modality contributions across cooking stages.} Bars show separately trained reduced-input minus full-model MAE. Positive values indicate benefits from retaining the removed modality. Early, middle, and late stages use [0,2), [2,4), and [4,6]. Error bars show conditional paired 95\% recording-bootstrap intervals.}
\label{fig:stage_gains}
\vspace{-7pt}
\end{figure*}

We next examined whether sensory contributions remained consistent throughout a cooking process. Removing olfactory increased hidden-state MAE by 0.007, 0.053, and 0.067 during early, middle, and late stages, respectively (Fig.~\ref{fig:stage_gains}). Audio provided its largest mean hidden-state benefit in the middle stage, while removing it slightly improved performance in the late stage. Although differences in recording composition limited direct stage comparisons, these results suggested that the usefulness of each modality changed as the process evolved. This motivated further investigation of stage-aware fusion strategies that adapt to the information available at different points in a process.

Temporal context also affected prediction. Longer audio observation windows reduced mean state-estimation errors, while increasing the delay between observations and prediction targets degraded performance across modalities (Fig.~\ref{fig:temporal_results} in Appendix~\ref{sec:extended_results}). Longer olfactory history also helped hidden-state estimation. With RGB and audio fixed at 3s, extending olfactory history to 10s reduced mean error on matched windows, although further extension did not consistently help (Appendix~\ref{sec:olfactory_history}). These results suggest that short observation windows can limit the contribution of olfactory sensing. Future models could account for possible temporal delays and relate process-level olfactory signals to individual surface histories.

\subsection{Memory Across Flips}
\label{sec:surface_memory}

Understanding a physical process may require remembering how its state developed, particularly when the object repeatedly changes visibility. During cooking, each surface accumulates changes across multiple periods of contact with the pan. We investigated whether models benefited from retaining these earlier observations across flips.

We compared independent observation windows (No memory), a shared temporal memory (Shared), and separate memories for each physical surface (Surface). GT-assisted variants used privileged ground-truth stage annotations. Last-init initializes memory from the latest visible observation and stage. Last-residual repeatedly supplies this starting information and predicts the starting stage plus a learned correction. Within this experiment, all models shared sensory inputs, elapsed time since food entry, annotated surface visibility, training, and evaluation protocols.

Surface-specific memory achieved hidden-state MAE of 0.363 between flips, improving upon both No memory (0.4402) and Shared memory (0.427), with a 17.5\% reduction relative to the matched No memory control (Table~\ref{tab:surface_memory}). 
Surface-specific memory also achieved the lowest errors among GT-assisted models, including inter-flip MAE of 0.307 versus 0.467 for Last-init and 0.404 for Last-residual.

These results revealed an important capability beyond short-window multimodal fusion. Tracking the identity and history of each physical surface improved estimation when that surface was no longer visible. The gap between memory strategies also suggested that cumulative history provided useful information beyond the latest-state inputs used by the evaluated models. These findings motivated models that maintain persistent and object-centric representations of evolving physical processes.

\begin{table}[t]
\setlength{\abovecaptionskip}{2pt}
\centering
\footnotesize
\renewcommand{\arraystretch}{0.85}
\caption{\textbf{Surface-state estimation with memory across flips.} Three-seed mean MAE. Hidden in between averages hidden intervals equally within each recording. Blue and red mark the best results without and with GT, respectively.}
\label{tab:surface_memory}
\setlength{\tabcolsep}{3pt}
\setlength{\aboverulesep}{1.5pt}
\setlength{\belowrulesep}{1.5pt}
\begin{tabular*}{\columnwidth}{@{\extracolsep{\fill}}lrrr@{}}
\toprule
Model & Visible & Hidden & \shortstack{Hidden\\in between}\\
\midrule
\multicolumn{4}{@{}l}{\textit{No stage input}}\\
No memory & 0.287 & 0.373 & 0.440\\
Shared & 0.254 & 0.325 & 0.427\\
Surface & {\color[rgb]{0.12,0.35,0.65}0.2492} & {\color[rgb]{0.12,0.35,0.65}0.2891} & {\color[rgb]{0.12,0.35,0.65}0.3631}\\
\midrule
\multicolumn{4}{@{}l}{\textit{With GT stage}}\\
Surface & {\color[rgb]{0.85,0.18,0.02}0.2059} & {\color[rgb]{0.85,0.18,0.02}0.2604} & {\color[rgb]{0.85,0.18,0.02}0.3073}\\
Last-init & 0.277 & 0.357 & 0.467\\
Last-residual & 0.212 & 0.348 & 0.404\\
\bottomrule
\end{tabular*}
\vspace{-6pt}
\end{table}

\subsection{Cross-Modal Signal and Property Prediction}
\begin{table}[]
\setlength{\abovecaptionskip}{1pt}
\centering
\footnotesize
\renewcommand{\arraystretch}{0.95}
\caption{\textbf{Generated RGB relative to real target RGB.} Three-seed means. The reference row shows absolute scores, and other rows show model-minus-reference differences. Classification uses percentage points, state MAE uses stage units, and food-region pixel MAE uses RGB in $[0,1]$. Diffusion state MAE uses eight-sample mean predictions. Red marks the best generator means.}
\label{tab:hidden_rgb_main}
\begingroup
\setlength{\tabcolsep}{5pt}
\resizebox{\columnwidth}{!}{%
\begin{tabular}{llrrrr}\toprule
Method & Input & Food F1 & Accuracy & State MAE & Pixel MAE\\\midrule
Real target RGB & Reference (absolute) & 98.957 & 98.958 & 0.723 & 0.000\\\midrule
U-Net & RGB & -8.944 & -8.450 & +0.300 & {\color[rgb]{0.85,0.18,0.02}+0.100}\\
U-Net & Audio+Olfactory & -88.544 & -81.633 & +1.404 & +0.131\\
U-Net & RGB+Audio+Olfactory & -9.640 & -8.772 & +0.322 & +0.100\\
SD1.5 + LoRA & RGB & -0.709 & {\color[rgb]{0.85,0.18,0.02}-0.694} & +0.179 & +0.130\\
SD1.5 + LoRA & Audio+Olfactory & -39.972 & -37.361 & +0.424 & +0.185\\
SD1.5 + LoRA & RGB+Audio+Olfactory & {\color[rgb]{0.85,0.18,0.02}-0.703} & {\color[rgb]{0.85,0.18,0.02}-0.694} & {\color[rgb]{0.85,0.18,0.02}+0.136} & +0.131\\\bottomrule
\end{tabular}%
}
\endgroup
\vspace{-4pt}
\end{table}

\noindent\textbf{Predicting olfactory observations from other senses.} We examined whether visual and acoustic observations could predict concurrent olfactory responses. Combining RGB and audio consistently improved olfactory reconstruction across all six evaluated methods. Direct regression achieved a standardized MAE of 0.340, compared with 0.370 for RGB and 0.417 for audio (Table~\ref{tab:gas_reconstruction_extended}). More complex approaches, including latent reconstruction and diffusion, did not consistently outperform direct regression. These findings demonstrated that visual and acoustic signals contained information predictive of olfactory responses, while also establishing a strong baseline for future methods seeking to capture more complex cross-modal relationships.

\noindent\textbf{Predicting the appearance of hidden surfaces.} We next evaluated whether multimodal observations could predict the appearance of a surface revealed after flipping. Since the exact hidden appearance is inherently uncertain, we also evaluated whether generated images preserved physically meaningful cooking-state information beyond pixel-level similarity. As shown in Table~\ref{tab:hidden_rgb_main}, Stable Diffusion 1.5 conditioned on RGB+Audio+Olfactory achieved 98.254\% food F1, close to the 98.957\% real-image reference. Its aggregated cooking-state MAE was 0.859, compared with 0.723 for real images under the same frozen evaluator. Individual samples achieved a state MAE of 0.926, improving upon copying the visible image (1.023).

However, recognizing food identity did not imply accurately reconstructing its hidden appearance. Copying the visible image achieved lower pixel MAE than multimodal diffusion (0.121 versus 0.131), while U-Net produced lower pixel error despite higher state-estimation error. These conflicting rankings exposed a challenge in evaluating and generating hidden physical states: visual similarity, semantic identity, and physical-state consistency did not necessarily agree. Future methods will need to account for the ambiguity of hidden-state prediction while preserving both appearance and physically meaningful state information. Complete metrics, comparisons with pre-flip image copying and target-image VAE reconstruction, and fixed visual examples are in Appendix~\ref{sec:extended_results}.

\noindent\textbf{Internal-temperature estimation.} The task also required inference beyond directly visible surface properties. On ten steak test recordings, olfactory achieved the lowest mean MAE of 11.539\,$^\circ$C, compared with 11.869\,$^\circ$C for RGB, while audio+olfactory achieved the lowest RMSE of 14.480\,$^\circ$C (Appendix Table~\ref{tab:temperature_results}). However, all paired MAE-improvement intervals relative to RGB included zero. These results remained exploratory given the limited test recordings, highlighting the difficulty of inferring internal physical properties from external sensory measurements and the need for broader evaluation.

\subsection{Sensor Configuration and Visual Robustness}

We finally examined whether multimodal sensing improved robustness when observations became unavailable. Under complete synthetic RGB occlusion, RGB+Audio+Olfactory achieved visible-state MAE of 0.663, compared with 1.197 for RGB alone, reducing error by 44.6\% (Fig.~\ref{fig:occlusion_results} in Appendix~\ref{sec:extended_results}). However, occlusion still increased the multimodal model's visible- and hidden-state errors from 0.392 and 0.472 to 0.663 and 0.788, respectively.  These results showed partial resilience in models trained with unmasked inputs and complementary modalities. Developing fusion methods that adapt to unexpected changing sensing conditions remains an important challenge.

Additional sensing coverage also improved performance. On matched paired observations, joint-unit sensing lowered visible- and hidden-state MAE to 0.356 and 0.454, compared with 0.377 and 0.470 for the better single unit. Averaging independent single-unit predictions performed similarly. When either joint-model RGB stream was masked, hidden-state MAE rose to 0.583 or 0.559 even though the other unit remained available. Joint sensing improved prediction with unmasked visual inputs, while the missing-stream results motivated fusion methods that explicitly accommodated unavailable cameras. Full comparisons are in Appendix~\ref{sec:extended_results}.

\section{Discussion, Conclusion, and Future Work}
\label{sec:discussion}

\texttt{CookLab} established an accessible benchmark for studying multimodal perception of evolving physical and chemical processes. Our experiments revealed several challenges beyond conventional sensory fusion. While complementary sensing improved cooking-state estimation, strong temporal priors showed that predicting process progress did not always require direct state information. Modality contributions varied across process stages, and surface-specific memory improved hidden-state estimation across repeated flips, highlighting the importance of tracking how physical states evolve over time. Hidden-surface generation further exposed differences between visual similarity and state fidelity, while sensor-occlusion experiments revealed the limitations of existing fusion strategies. Our findings motivate models that integrate complementary sensory information, maintain persistent state representations, and reason about partially observed processes.

The current benchmark was limited to nine food categories in a controlled tabletop setting. Future research could investigate generalization to new materials, experimental conditions, and environments, along with more physical and chemical state measurements. \texttt{CookLab} provides a starting point for developing multimodal process-monitoring and prediction models for potential use in manufacturing and scientific laboratory automation.

\clearpage
\section{Acknowledgement}

This work was supported in part by DARPA TIAMAT program under award HR00112490419, ARO under award W911NF2410405, ARL STRONG program under awards W911NF2320182, W911NF2220113, and W911NF242021, and the Engineering Research Centers Program of the National Science Foundation under NSF Cooperative Agreement No.EEC-2133504.
{
    \small
    \bibliographystyle{ieeenat_fullname}
    \bibliography{main}
}

\onecolumn
\appendix
\setcounter{figure}{0}
\setcounter{table}{0}
\renewcommand{\thefigure}{S\arabic{figure}}
\renewcommand{\thetable}{S\arabic{table}}
\renewcommand{\theHfigure}{supplement.\arabic{figure}}
\renewcommand{\theHtable}{supplement.\arabic{table}}
\captionsetup{font=small,labelfont=normalfont,textfont=normalfont}
\section{Olfactory Sensor Array}
\label{sec:sensor_specs}
\label{sec:gas_sensor_inventory}

Table~\ref{tab:voc-channel-models} lists the eleven olfactory sensing channels and their nominal response targets. VOC1--VOC11 identify channels responding to organic and inorganic substances and their mixtures. All channels report voltage in volts. The target labels describe nominal response categories. Species selectivity and compound concentrations are uncalibrated.

\begin{table}[htbp]
    \centering
\footnotesize
\renewcommand{\arraystretch}{0.95}
\setlength{\tabcolsep}{9pt}
    \caption{\textbf{Olfactory sensing channels and nominal response targets.}}
    \label{tab:voc-channel-models}
    \begin{tabular}{llll}
        \toprule
        Channel & Sensor label & Model & Nominal target / response \\
        \midrule
        VOC1 & EtOH & GM-302B & Ethanol \\
        VOC2 & VOC & GM-502B & Volatile organic compounds \\
        VOC3 & Odor & GM-512B & Odor / mixtures \\
        VOC4 & H2 & GMV-2021B & Hydrogen \\
        VOC5 & CO & GM-702B & Carbon monoxide \\
        VOC6 & HCHO & SMD1001 & Formaldehyde \\
        VOC7 & H2S & GM-602B & Hydrogen sulfide \\
        VOC8 & CH4 & GM-402B & Methane \\
        VOC9 & NH3 & GM-802B & Ammonia \\
        VOC10 & Smoke & GM-202B & Smoke \\
        VOC11 & NO2 & GM-102B & Nitrogen dioxide \\
        \bottomrule
    \end{tabular}
\end{table}

\section{Collection and Annotation Details}
\label{sec:dataset_details}

\subsection{Cooking Conditions}
Table~\ref{tab:cooking-variables} lists the conditions varied across cooking recordings.
\begin{table}[!htbp]
    \centering
\footnotesize
\renewcommand{\arraystretch}{0.95}
\caption{\textbf{Cooking conditions varied across recordings.}}
    \label{tab:cooking-variables}
    
    \setlength{\tabcolsep}{4pt}
    \begin{tabular}{@{}p{0.27\linewidth}p{0.64\linewidth}@{}}
        \toprule
        \textbf{Variable} & \textbf{Settings} \\
        \midrule
        Temperature &
        Other foods at 150 or 350\,\(^\circ\)F\newline
        Steak at 350 or 425\,\(^\circ\)F \\
        Heating time &
        Quick-cooking foods for 3 or 5 min\newline
        Steak for 5 or 8 min \\
        Food shape & Varied across runs \\
        Oil & Added before heating or omitted \\
        Seasoning & Added or omitted \\
        \bottomrule
    \end{tabular}
\end{table}

\subsection{Food-Specific Stage Definitions}
Table~\ref{tab:cooking-states} defines the original food-specific stage scales before rescaling. The egg scale applies to both egg and mixed egg, and the onion scale applies to both white and red onion. Dashes indicate stages that are not defined for the corresponding food.
\begin{table}[!htbp]
    \centering
\footnotesize
\renewcommand{\arraystretch}{0.95}
\caption{\textbf{Original food-specific cooking stages before rescaling to 0--6.} Dashes indicate undefined stages.}
    \label{tab:cooking-states}
    \setlength{\tabcolsep}{3pt}
    \begin{tabular}{@{}c*{7}{p{0.12\textwidth}}@{}}
        \toprule
        \textbf{State} & \textbf{Bread} & \textbf{Egg} & \textbf{Steak} & \textbf{Mushroom} & \textbf{Onion} & \textbf{Tomato} & \textbf{Olive oil} \\
        \midrule
        \textbf{0} & Raw & Raw & Raw & Raw & Raw & Raw & Still \\
        \textbf{1} & Warming & Warming & Searing & Moist & Softening & Blistering & Warming \\
        \textbf{2} & Light golden & Setting & Crust forming & Shrinking & Light golden & Splitting & Shimmering \\
        \textbf{3} & Golden brown & Firm & Browned & Browned & Golden brown & Soft & Hazy \\
        \textbf{4} & Deep golden & Browning & Well browned & Crisp edges & Caramelized & Breaking down & Smoking \\
        \textbf{5} & Dark brown & Overcooked & Burnt & Deeply browned & Deep caramel & Reduced & - \\
        \textbf{6} & Burnt & Burnt & - & Burnt & Burnt & Burnt & - \\
        \bottomrule
    \end{tabular}
\end{table}

\subsection{Label Construction Details}
One annotator assigns food-specific stage scores, and a second annotator checks every stage annotation for two-sided foods and 20\% for the remaining foods. When scores disagree, we average them on the original food-specific scale and correct erroneous timestamps. Scores are rescaled to 0--6 after verification.

Steak stages use an original 0--5 range and are multiplied by 1.2. Olive-oil stages use 0--4 and are multiplied by 1.5. The other foods already use the 0--6 range and retain their verified scores. Scaled scores are not rounded. Only annotations that change a surface's stage value form interpolation nodes. Repeated annotations at the same stage are retained for traceability but do not further constrain the curve. Surfaces without enough valid nodes receive no continuous labels. Both surface trajectories start at zero when food enters the pan. These initial values are assumed during label construction and are not independently observed for both surfaces at that instant.


\section{Benchmark Implementation Details}
\label{sec:benchmark_details}

This appendix supplements Section~\ref{sec:benchmark} with sample construction, preprocessing, model configurations, training budgets, and metric aggregation.

\subsection{Task Eligibility and Sample Construction}
\label{sec:details_benchmark_tasks}
\label{sec:native_input_details}

Each task inherits the recording-level assignments in Section~\ref{sec:dataset_splits} and selects samples with valid inputs and targets. Methods within an experiment use matched evaluation samples.

Hidden-state estimation requires valid state trajectories for distinguishable physical surfaces, while flip-paired prediction tasks additionally require eligible flip events. No flip events were recorded for white onion, red onion, or olive oil, so these categories do not contribute flip-paired prediction targets.

Table~\ref{tab:benchmark_tasks_extended} summarizes the targets and metrics. The primary perception tasks use all seven nonempty combinations of RGB, audio, and olfactory inputs.

\begin{table}[t]
    \centering
\footnotesize
\renewcommand{\arraystretch}{0.95}
\caption{\textbf{Prediction targets and metrics for the primary and additional tasks.}}
    \label{tab:benchmark_tasks_extended}
    \setlength{\tabcolsep}{3pt}
    \begin{tabular}{@{}p{0.30\linewidth}p{0.40\linewidth}p{0.22\linewidth}@{}}
        \toprule
        \raggedright Task & \raggedright Target & \raggedright Metrics \tabularnewline
        \midrule
        \multicolumn{3}{@{}l}{\textit{Primary perception tasks}} \\
        \raggedright Food recognition & \raggedright Food category & \raggedright Accuracy, macro-averaged F1 \tabularnewline
        \raggedright Surface-state estimation & \raggedright Visible or hidden state at window end & \raggedright MAE, RMSE \tabularnewline
        \midrule
        \multicolumn{3}{@{}l}{\textit{Additional prediction tasks}} \\
        \raggedright Olfactory signal reconstruction & \raggedright One mean response per channel over the final second, forming a vector in $\mathbb{R}^{11}$ & \raggedright MAE (standardized units) \tabularnewline
        \raggedright Internal temperature & \raggedright Mean of two internal probe readings & \raggedright MAE / RMSE, $^\circ$C \tabularnewline
        \raggedright Hidden-surface RGB & \raggedright Post-flip pan-region RGB image & \raggedright Image similarity, category and state fidelity \tabularnewline
        \raggedright Pan-region temperature & \raggedright Mean post-flip pan-region temperature & \raggedright MAE / RMSE, $^\circ$C \tabularnewline
        \bottomrule
    \end{tabular}
\end{table}

\paragraph{Process perception.}
Visible- and hidden-state models are trained separately using the continuous 0--6 labels at the observation-window endpoint (Section~\ref{sec:dataset_annotations}). The primary sensor models receive neither ground-truth food identity nor elapsed time. The contextual diagnostics below evaluate these inputs separately.

\paragraph{Cross-modal and hidden-property prediction.}
Olfactory signal reconstruction uses three seconds of RGB, audio, or both to predict the mean response of each of the 11 channels over the final second of the observation window, yielding a vector in $\mathbb{R}^{11}$. Targets undergo startup baseline correction and channel-wise standardization using training-set statistics. Target olfactory signals are not predictor inputs.

Internal-temperature estimation uses steak recordings with valid readings from two internal probes. Their arithmetic mean at the observation-window endpoint represents temperature at the two measured locations. We compare the seven combinations of RGB, audio, and olfactory inputs. Probe histories, elapsed time, and ambient temperature and humidity are excluded from the inputs.

Hidden-surface RGB targets are the post-flip pan-region images, including the food and its layout. As described in Section~\ref{sec:benchmark_tasks}, these images provide approximate supervision for the earlier hidden appearance because heating, deformation, and movement can occur during flipping. Post-flip pan-region temperature prediction uses a region containing both food and exposed cookware and includes a comparison with pre-flip thermal observations. Each experiment specifies its input combinations and uses samples with valid inputs and targets.

\paragraph{Time alignment and valid endpoints.}
Sensor timestamps and annotations are aligned on a timeline measured from the ROS bag recording start time specified in its metadata. Annotation intervals are start-inclusive and end-exclusive. Each prediction time uses the annotation interval containing it, and input windows must remain inside available annotation intervals and after food entry. State endpoints with a flip flag, unknown visibility, or missing target are excluded.

\paragraph{RGB and audio preprocessing.}
Each three-second RGB window uses one frame near the center of each successive one-second bin. The maximum discrepancy between requested and matched frame times is 0.25 seconds. The visual pipeline pads the image to $224\times224$, extracts a $64\times64$ circular cookware region, and encodes it using frozen DINOv2. Native mono audio is sampled at 48 kHz and resampled to 16 kHz for BEATs. The audio start time is estimated from the first twenty 0.1-second packet endpoints, with packet-timing residuals checked within each window. Windows with audio packet-timing residual magnitudes above 0.35 seconds are excluded.

\paragraph{Olfactory preprocessing.}
Board-sensor timestamps are expressed in seconds from the start of the corresponding ROS bag recording. Olfactory measurements retain their native sampling rate of approximately 4 Hz. For each channel, the startup baseline is the average of five one-second means over $[2,7)$ seconds from recording start. Three-second olfactory windows contain 9--16 valid samples. Nonfinite readings and negative raw voltages are rejected, and sequences are padded to sixteen time steps with a valid-length mask. Training-set channel statistics standardize baseline-corrected values. Padding is zeroed after normalization. The dataset and feature metadata record timestamp origins, sequence lengths, and validity checks.

\subsection{Model Configuration and Training}
\label{sec:details_benchmark_models}

\paragraph{Perception and temperature regression.}
The primary RGB and audio baselines use frozen pretrained DINOv2~\cite{oquab2023dinov2} and BEATs~\cite{chen2023beats} encoders, respectively, while a Transformer encodes olfactory time series. Classification or regression heads operate on individual or fused modality features.

For the primary perception models, RGB features are projected from 384 to 128 dimensions and aggregated by a 128-dimensional GRU. Audio is projected to 128 dimensions. The olfactory encoder uses an 11-to-128 projection, positional encoding, and two Transformer layers with four attention heads, feed-forward width 512, and dropout 0.1. Valid time steps are pooled. The three modality slots are concatenated, using zeros for absent modalities, and passed through a 128-dimensional hidden layer with ReLU and dropout 0.1.

Internal-temperature estimation follows the multimodal regression setup. Pan-region temperature prediction uses frozen visual and audio features, together with the mean and standard deviation of olfactory responses within the observation window.

\paragraph{Longer olfactory histories.}
For the history-length experiments in Appendix~\ref{sec:olfactory_history}, RGB and audio use the final three seconds, while olfactory inputs use the native sequence ending at the same prediction time. Sequences of 3, 10, 20, and 60 seconds are padded to 16, 51, 101, and 301 time steps, respectively, with the same training-set channel normalization. Padding is zeroed after normalization and excluded from Transformer attention and mean pooling by a valid-length mask. The two-layer olfactory Transformer retains its primary configuration, with sinusoidal positional encoding extended to the corresponding sequence capacity. Early training endpoints use only the history available since food entry. Matched validation and test endpoints require complete 60s histories.

\paragraph{Olfactory signal reconstruction.}
Table~\ref{tab:olfactory_reconstruction_configuration} summarizes the six predictors. Frozen pretrained DINOv2 and BEATs features are projected to 128 dimensions by trainable layers, with a GRU aggregating RGB frames. All predictors receive only the specified RGB/audio inputs and predict eleven standardized channel responses.

\begin{table}[t]
\centering
\footnotesize
\renewcommand{\arraystretch}{0.95}
\caption{\textbf{Olfactory reconstruction configurations.} PCA denotes principal component analysis, AE autoencoder, and MSE mean squared error. Smooth-L1 uses transition parameter one.}
\label{tab:olfactory_reconstruction_configuration}
\setlength{\tabcolsep}{4pt}
\begin{tabular}{@{}p{0.14\linewidth}p{0.38\linewidth}p{0.43\linewidth}@{}}\toprule
Method & Key configuration & Objective\\\midrule
Direct & Linear response head & Response smooth-L1.\\
PCA & Eight training-fitted components with a fixed inverse projection & Decoded-response smooth-L1.\\
Frozen AE & Frozen pretrained 11--32--8 encoder and 8--32--11 decoder with GELU & Decoded-response smooth-L1 plus standardized-latent MSE, each with weight one.\\
Tuned AE & Same AE with a frozen encoder. Decoder learning rate is one-tenth the predictor rate. & Frozen AE objective plus 0.1 times AE reconstruction smooth-L1.\\
\shortstack[l]{Masked\\Transformer} & One layer, width 128, four heads, feed-forward width 256, and dropout 0.1. Olfactory input is fully masked. & Response smooth-L1 at the masked modality.\\
Diffusion & Two 256-dimensional GELU hidden layers, a 64-step cosine schedule, and 16 deterministic DDIM steps. Output is the fourth-smallest of eight fixed samples per channel. & Velocity-prediction MSE.\\\bottomrule
\end{tabular}
\end{table}

All predictors and AE pretraining use the AdamW settings, balanced sampling, and optimization budget below. Learning rates are selected by three-seed mean validation standardized MAE, with checkpoints selected separately per seed. AE pretraining uses response smooth-L1. Reconstruction from measured olfactory responses is reported separately as a reference.

\paragraph{Losses and sampling.}
Food recognition uses cross-entropy loss. Surface-state estimation uses confidence-weighted smooth-L1 loss with transition parameter one. AdamW uses weight decay $10^{-4}$ and a gradient-norm clipping threshold of 1. State confidence is a deterministic distance-to-anchor weight. It equals one at the closest valid physical-surface anchor and halves for every 60 seconds of separation from that anchor, evaluated at the center of the corresponding annotation interval. A batch's confidence-weighted smooth-L1 losses are divided by the sum of its confidence weights. Evaluation does not weight errors by this confidence. Training draws balance foods, recordings within food, views within recording, and windows within view.

\paragraph{Optimization budget.}
Primary predictors use batch size 128 for at most 200 rounds, with 16,384 balanced training draws per round and early stopping after 12 rounds without validation improvement. Learning-rate candidates are $10^{-3}$ and $3\times10^{-4}$, with three fixed seeds.

\subsection{Metric Aggregation and Statistical Comparisons}
\label{sec:details_benchmark_protocol}

\paragraph{General settings and aggregation.}
All tasks follow the recording-level splits and validation-based model selection described in Section~\ref{sec:dataset_splits}. Each experiment reports its eligible recordings and samples and compares methods on matched evaluation data. We report accuracy and macro-averaged F1 for recognition, MAE and RMSE for state and temperature regression, and MAE in standardized sensor-response units for olfactory signal reconstruction.

For the primary learned models, we report the mean and standard deviation of performance across three training seeds. Paired intervals use 5,000 recording-bootstrap draws, stratified within food where applicable. They quantify recording-level uncertainty conditional on the selected models, with retraining and model selection held fixed.

We compute food-recognition accuracy by averaging window-level correctness within each camera view, then averaging across views within each recording, and finally averaging equally across recordings. Surface-state errors first average windows within view, then views within recording, recordings within food, and foods equally. Olfactory signal reconstruction uses channel-averaged standardized errors and food-balanced recording aggregation. Image-task metrics average views within event, events within recording, recordings within food, and foods equally.

For primary recognition macro-F1, window contributions first form a weighted confusion matrix with equal recording weight after view averaging. Per-class F1 values are then averaged over the fixed class set. Food-recognition accuracy is used to assess category prediction after olfactory replacement. State RMSE is computed by taking the square root after aggregating squared errors with the food, recording, and view weights.

\subsection{Context Priors and Controlled Comparisons}
\label{sec:alignment_details}

\paragraph{Simple baselines.}
Constant state predictions use training-set means or medians with the task's food, recording, or view weights. Food-conditioned versions use ground-truth category and are privileged diagnostics. Food-majority prediction uses independent training-recording counts. Elapsed time is measured from the start of the ROS bag recording. Time models use a quadratic spline with five training-fitted knots. Food-conditioned time models fit category-specific trajectories. State models use ridge regression and food-time classification uses logistic regression. Sensor-linear baselines use mean frozen DINOv2 frame features, BEATs features, and olfactory-window means and standard deviations, bypassing the GRU and olfactory Transformer. All scalers are fitted on training data. Regularization is selected from 0.01, 0.1, 1, 10, and 100 using validation MAE or macro-F1. Logistic inverse regularization is the reciprocal. Deterministic baselines report a single score.

\paragraph{Olfactory replacement and evaluation samples.}
Within each recording, replacement olfactory windows are sampled from the same camera view at least 60 seconds before or after the original window. Cross-recording replacements use windows from another recording of the same food and camera view within the same data split. Each replacement includes all eleven olfactory channels and the valid sequence length. The two views share the selected replacement recording and time. Replacement selection does not use cooking-stage labels. Evaluated samples must support both replacement strategies. The experiments include 49 food-recognition, 49 visible-state, and 23 hidden-state test recordings. We report food-recognition accuracy to assess whether category prediction is preserved after olfactory replacement.

Frozen evaluations use 20 fixed sets of olfactory-window assignments for each strategy and three selected models trained with different random seeds. Retraining compares aligned, within-recording, and same-food cross-recording conditions using the same eligible samples within each split. Each condition tests two learning rates and three seeds (54 fits over three targets), with selection based only on validation performance. Replacement olfactory windows are resampled each training round. Validation uses five fixed sets of olfactory-window assignments, and the selected models are tested with twenty sets. Aligned retraining supplies its own control because the eligible training cohort differs from the primary benchmark. Model architecture, frozen encoders, and training normalization follow the primary setup. Ground-truth food labels are used only to select replacement windows and are not predictor inputs.

For paired state intervals, absolute errors average within view, then recording, then across olfactory-window assignments and training seeds. We subtract aligned recording errors from shuffled recording errors and bootstrap complete paired recordings 5,000 times within food, preserving food weights. Intervals condition on the selected models and fixed sets of olfactory-window assignments. Repetitions are not additional statistical units. Frozen and retrained experiments use separate controls and fixed olfactory-window assignments. Comparisons between these experiments are descriptive. Aligned visible/hidden MAE is 0.412/0.439 for frozen models and 0.417/0.456 for retrained models.

\paragraph{Temporal, environmental, and sensing controls.}
Primary perception baselines use three-second windows. Observation-duration experiments separately train models with 1, 3, 5, 10, and 20 seconds of input and compare them at matched target times. To evaluate sensitivity to outdated observations, we keep the three-second model fixed and shift its input window earlier while keeping the target time unchanged.

To assess whether olfactory inputs improve prediction beyond environmental measurements, we compare models using RGB, audio, ambient temperature, and humidity with matched models that also receive olfactory responses. Channel analyses train models using individual olfactory channels and retrain the full-channel model after removing each channel in turn.

Sensor-configuration experiments compare inputs from either sensor unit, joint inputs from both units, and the average predictions of the two single-unit models, using matched windows and targets. To evaluate visual robustness, we mask the RGB region of interest before encoding or simulate camera unavailability, keeping models trained on clean inputs fixed. Camera-unavailability tests mask only the designated RGB input while retaining audio and olfactory inputs.

\subsection{Image Generation and Evaluation}
\label{sec:generation_details}

\paragraph{Models and reference baselines.}
Hidden-surface RGB baselines include a conditional U-Net~\cite{ronneberger2015unet} and pretrained Stable Diffusion 1.5~\cite{rombach2022latent} adapted with LoRA~\cite{hu2021lora}. The image codec uses a pretrained variational autoencoder~\cite{kingma2013vae,rombach2022latent}. Copying the pre-flip image provides a simple reference. Target-image autoencoder reconstruction is reported separately as a codec reference.

\paragraph{Checkpoints and spatial conditioning.}
The checkpoints are \texttt{stable-diffusion-v1-5/stable-diffusion-v1-5} (revision \texttt{451f4fe16113}) for the denoiser and \texttt{stabilityai/sd-vae-ft-mse} (revision \texttt{31f26fdeee13}) for the image codec. LoRA rank is eight.

The whole-pan generators share a frozen image VAE. Images are encoded at $256\times256$ into $4\times32\times32$ spatial latents and scored at $128\times128$ after decoding. RGB conditions comprise three 384-dimensional DINOv2 frame features and the last visible pan-image latent. Audio uses a 768-dimensional BEATs feature. Olfactory conditioning uses eleven window means and eleven standard deviations. 

For SD1.5, linear projections produce 768-dimensional conditioning tokens, with three RGB tokens and one token each for audio and olfactory inputs. The visible-image latent is concatenated with the noisy target latent at an eight-channel input convolution. The model using only audio and olfactory inputs supplies a zero spatial condition. Trainable parameters are this input adaptation, feature projections, and rank-eight LoRA modules in attention query, key, value, and output projections. The remaining pretrained denoiser is frozen.

The conditional U-Net modulates its convolutional blocks through feature-dependent scale and bias and directly predicts image latents.

\begin{table}[t]
\centering
\footnotesize
\renewcommand{\arraystretch}{0.95}
\caption{\textbf{Hidden-surface RGB generation settings.} Budgets count complete passes over training pairs. Both models use three seeds, AdamW with weight decay 0.0001, and validation-based selection.}
\label{tab:generator_configuration}
\begin{tabular}{p{.25\linewidth}p{.32\linewidth}p{.33\linewidth}}\toprule
Setting & Spatial U-Net & SD1.5 + LoRA\\\midrule
Rate candidates & 0.001, 0.0003 & 0.0001, 0.00003\\
Effective / microbatch & 32 / 8 & 32 / 4\\
Maximum passes / patience & 200 / 12 & 200 / 12\\
Training loss & Pan L1 + 0.1 LPIPS + 0.1 latent MSE & Noise-prediction MSE\\
Validation selection & Pan MAE + 0.1 LPIPS & Fixed-noise MSE at steps 100, 350, 600, 850\\
Inference & One direct prediction & 20 DDIM steps, eight fixed samples\\\bottomrule
\end{tabular}
\end{table}

Table~\ref{tab:generator_configuration} summarizes training and inference settings. SD1.5 training samples diffusion steps from 0--999. DDIM inference uses zero stochastic update parameter. Diversity comes from the eight initial noise draws, with no target-dependent sample selection. The feature projections and spatial adapter are trained on cooking pairs. Food-region evaluation uses target-side masks as scoring regions, not as generator inputs. Evaluation uses predefined pair times, preprocessing, and scoring masks.

Generated-image recognition first averages class probabilities across the fixed samples for each pair before selecting a category. Its confusion matrix balances views within events, events within recordings, recordings within foods, and foods equally. Macro-F1 averages the food classes represented in these pairs, while model outputs retain all nine classes. The olfactory-replacement diagnostic above averages F1 over the fixed nine-class set.

\paragraph{Image metrics and frozen evaluator.}
We report pixel MAE, structural similarity, and perceptual distance over pan and food regions. Category and state evaluation reuse the RGB-only DINOv2 encoder and recognition and visible-state heads, including their original training normalization and validation-selected checkpoints. Test recordings are excluded from fitting and selection, and the evaluator stays frozen throughout generator training and scoring. Each image feature fills the three frame slots expected by the evaluator. Real target and generated images are scored separately through this same pipeline against human annotations, with real-image performance serving as the evaluator reference.

Image evaluation uses 244 pairs from 23 recordings for recognition and 154 pairs from 19 recordings for post-flip state estimation. Pixel errors average across generated samples. Stochastic models generate eight fixed samples per input without target-based best-sample selection. State errors are reported both after averaging the eight state predictions and by averaging their individual errors. These summaries measure the mean prediction and average single-sample performance, respectively. Generated images correspond to post-flip states, so their errors are reported separately from pre-flip hidden-state regression.

\subsection{Surface Memory Across Flips}
\label{sec:surface_memory_details}

These experiments compare models that accumulate observations across flips with models initialized from the latest visible observation and stage of a surface. All variants use the same supervised endpoints and receive annotated timing and surface visibility in addition to RGB, audio, and olfactory inputs.

\paragraph{Memory models.}
All recurrent models use a 64-dimensional GRU and a regression head with a 32-dimensional hidden layer. No memory processes each observation window with a fresh GRU state. Shared maintains one memory for each recording and camera view. Surface maintains one memory for each physical surface, with shared GRU parameters. Both surface memories update from the current observations and surface-role features, including when the corresponding surface is hidden. The GT-assisted Surface model supplies the latest available visible-side stage, the time since that annotation, and its availability flag directly to the output head. These additional inputs enter the model after the recurrent memory update.

Last-init starts a new GRU state for each hidden interval using the latest available visible observation and stage. Last-init and Last-residual use either frozen-model stage predictions or GT annotations. A learned projection combines the visual feature, stage, and availability flags to initialize memory, which is reset between hidden intervals. Visible endpoints are processed independently. The times since the image and stage observations are supplied separately at every update.

Last-residual also supplies the projected starting information at each recurrent step and to the output head. It predicts the starting stage plus a learned correction that can be positive or negative, with the correction output layer initialized to zero. This changes both how the starting information is supplied and how the output is predicted. Missing starting inputs are represented by zeros and availability flags, allowing both models to use all recordings. Predictions can increase or decrease and are evaluated without clipping.

\paragraph{Observation features and context.}
Each observation combines the mean of three frozen 384-dimensional DINOv2 frame features, a 768-dimensional BEATs feature, and the mean and standard deviation of each of the eleven olfactory channels. All models in this memory comparison share normalization fitted on the training data. The resulting 1,174-dimensional feature is projected to 128 dimensions and then to 64. Additional context includes the time gap between observations, elapsed time since food entry, visible-surface identity, and validity indicators. These annotated timing and visibility inputs are specific to the memory-across-flips comparison. Three-second input windows can overlap the preceding flip, and observation times need not be spaced one second apart.

\paragraph{Stage inputs and timing.}
Predicted stages come from frozen No memory models trained with the corresponding seed and selected using validation data. On the training split, these models predict stages for the same recordings used to fit them. GT stages come directly from the original visible-side annotation points before interpolation.

The starting image and stage for each hidden interval must precede flip start by at least one second. These inputs remain fixed until the surface reappears, while the time since each observation increases. The image and GT stage can come from different times. Across post-flip test windows with both available, the median difference between the times since the GT annotation and image observation is 34.26 seconds, computed with equal weight per window.

At visible endpoints, GT inputs can include annotations up to the current time. GT-assisted models thus use privileged annotation inputs. For all memory variants, we verify that removing future observations leaves earlier predictions unchanged. For Last-init and Last-residual, using either predicted or GT stages, we also verify that changing sensory features before a hidden interval leaves its hidden prediction unchanged when the starting image and stage inputs are held fixed. These models start each interval from those inputs without carrying memory from earlier intervals. Shared and Surface instead retain accumulated memory across intervals, so this second check applies only to Last-init and Last-residual.

\paragraph{Data and training.}
The experiments use all 198 eligible state-training recordings, with 65,079 visible and 29,570 hidden supervised windows. Hidden supervision covers 88 training recordings. Foods with whole-food state annotations contribute visible supervision. Validation uses 41 visible-state and 18 hidden-state recordings, and testing uses 49 and 23, respectively.

Each model uses three seeds and learning-rate candidates of 0.001 and 0.0003. Training runs for at most 200 complete passes over all training views, with eight views per batch and early stopping after 12 passes without validation improvement. AdamW uses weight decay 0.0001 and gradient clipping at norm one. Confidence-weighted smooth-L1 loss uses the original weights for food categories, recordings, views, and windows. The mean of the visible- and hidden-state validation MAEs determines checkpoint and learning-rate selection before test evaluation.

\paragraph{Evaluation.}
Full-test-set metrics follow the primary state aggregation. Evaluation between flips covers 85 valid hidden intervals from 18 recordings and 5,550 windows. It excludes initial hidden periods before the first completed flip. Final hidden intervals may be partially observed at the end of a recording. Errors are averaged over windows within each view, views within each interval, intervals within each recording, recordings within each food category, and then equally across food categories. After averaging errors across seeds, paired intervals use 5,000 recording-bootstrap draws within food categories and condition on the selected models.

\section{Extended Benchmark Results}
\label{sec:extended_results}

\subsection{Architectures and Olfactory Channels}
The tested encoders ranked differently across prediction targets. CLIP achieved the lowest visible-state MAE (0.469), whereas DINOv2 achieved the lowest hidden-state MAE (0.534). BEATs achieved the lowest mean state errors among the tested audio models. These rankings support evaluating representations separately for each target. The evaluated models also differ in capacity and pretraining.

Table~\ref{tab:architecture_results} reports all tested architectures on the primary test windows. DINOv2, BEATs, and the olfactory Transformer correspond to the unimodal baselines in Table~\ref{tab:perception_results}.

\begin{table}[!htbp]
\centering
\footnotesize
\renewcommand{\arraystretch}{0.95}
\caption{\textbf{Unimodal architecture comparison.} Mean $\pm$ sample SD across three seeds on matched primary test windows. Food metrics use percentages. DINOv2, BEATs, and the olfactory Transformer reproduce the corresponding unimodal results in Table~\ref{tab:perception_results}. Models retain their original validation-selected checkpoints.}
\label{tab:architecture_results}
\setlength{\tabcolsep}{4pt}
\begin{tabular}{lrrrrrr}\toprule
& \multicolumn{2}{c}{Food recognition} & \multicolumn{2}{c}{Visible state} & \multicolumn{2}{c}{Hidden state}\\
Architecture & Accuracy $\uparrow$ & Macro-F1 $\uparrow$ & MAE $\downarrow$ & RMSE $\downarrow$ & MAE $\downarrow$ & RMSE $\downarrow$\\\midrule
\multicolumn{7}{l}{\textit{RGB}}\\
CLIP ViT-B/32 & $99.868\pm0.043$ & $99.882\pm0.039$ & $0.469\pm0.009$ & $0.641\pm0.008$ & $0.623\pm0.004$ & $0.827\pm0.005$\\
DINOv2 ViT-S/14 & $99.895\pm0.068$ & $99.872\pm0.092$ & $0.514\pm0.020$ & $0.668\pm0.021$ & $0.534\pm0.030$ & $0.743\pm0.036$\\
DINOv3 ViT-S/16 & $99.975\pm0.026$ & $99.970\pm0.034$ & $0.489\pm0.010$ & $0.667\pm0.016$ & $0.566\pm0.026$ & $0.811\pm0.021$\\
\midrule
\multicolumn{7}{l}{\textit{Audio}}\\
Log-Mel CNN & $56.645\pm1.538$ & $57.227\pm1.630$ & $0.621\pm0.003$ & $0.821\pm0.003$ & $0.831\pm0.007$ & $1.107\pm0.020$\\
BEATs & $58.587\pm0.582$ & $57.302\pm0.628$ & $0.612\pm0.005$ & $0.811\pm0.009$ & $0.784\pm0.011$ & $1.017\pm0.021$\\
AST & $55.145\pm0.527$ & $51.601\pm0.845$ & $0.741\pm0.016$ & $0.973\pm0.015$ & $0.933\pm0.010$ & $1.227\pm0.008$\\
\midrule
\multicolumn{7}{l}{\textit{Olfactory}}\\
CNN & $66.152\pm0.921$ & $62.741\pm0.776$ & $0.569\pm0.016$ & $0.768\pm0.015$ & $0.589\pm0.005$ & $0.800\pm0.008$\\
GRU & $63.736\pm0.709$ & $60.445\pm0.725$ & $0.597\pm0.016$ & $0.811\pm0.026$ & $0.608\pm0.012$ & $0.841\pm0.019$\\
Transformer & $65.557\pm1.676$ & $61.597\pm2.280$ & $0.579\pm0.031$ & $0.776\pm0.040$ & $0.602\pm0.019$ & $0.832\pm0.012$\\
TCN & $64.525\pm1.155$ & $60.657\pm1.957$ & $0.564\pm0.010$ & $0.773\pm0.012$ & $0.589\pm0.009$ & $0.808\pm0.017$\\
LSTM & $64.031\pm1.359$ & $59.912\pm2.824$ & $0.570\pm0.011$ & $0.782\pm0.012$ & $0.590\pm0.021$ & $0.800\pm0.027$\\
\bottomrule
\end{tabular}
\end{table}

\begin{figure}[!htbp]
\centering
\includegraphics[width=\textwidth]{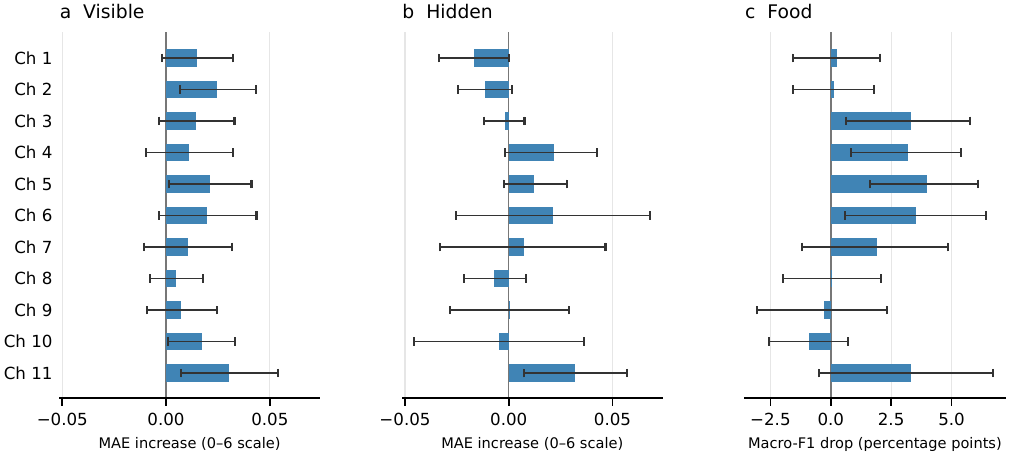}
\caption{\textbf{Olfactory channel removal.} Olfactory-only models are retrained after removing each channel. Bars show the three-seed mean increase in state MAE or decrease in food macro-F1 relative to the all-channel model. Positive values indicate that removal hurts performance.}
\label{fig:olfactory_channel_removal}
\end{figure}

Channel contributions differed across tasks (Figure~\ref{fig:olfactory_channel_removal}). Removing channel 11 and retraining increased visible-state MAE by 0.031, with a paired 95\% interval from 0.007 to 0.054, and hidden-state MAE by 0.032, with an interval from 0.007 to 0.057. Other channel removals had larger mean effects on food recognition. Some removals reduced mean error, although their intervals crossed zero. We retained all eleven channels because the channels providing predictive benefits differed across tasks.

\subsection{Context Priors and Olfactory Alignment}
Table~\ref{tab:context_baselines_extended} reports the complete state-baseline comparison on the primary 49/23-recording test cohorts. Linear RGB food recognition achieved 99.930\% accuracy, compared with 99.895\% for the primary RGB model. Simple frozen-feature readouts therefore already captured food identity well. Time-only food accuracy was 19.495\%, and the training-majority prior achieved 16.327\%. These controls show that elapsed time alone does not explain the high recognition accuracy.

\begin{table}[!htbp]
\centering
\footnotesize
\renewcommand{\arraystretch}{0.95}
\caption{\textbf{Complete simple state baselines.} MAE / RMSE on 49 Visible and 23 Hidden recordings. Models are selected using validation data only. Food-conditioned priors use privileged ground-truth food identity.}
\label{tab:context_baselines_extended}
\begin{tabular}{lrr}\toprule
Predictor & Visible & Hidden\\\midrule
Training median & .972 / 1.252 & 1.073 / 1.389\\
Training mean & 1.005 / 1.236 & 1.068 / 1.358\\
Food median & .990 / 1.265 & .988 / 1.342\\
Food mean & .981 / 1.229 & .986 / 1.274\\
Time spline & .492 / .664 & .602 / .806\\
Food + time spline & .414 / .579 & .473 / .644\\
Linear RGB & .568 / .749 & .597 / .798\\
Linear Audio & .648 / .847 & .796 / 1.045\\
Linear Olfactory & .714 / .917 & .778 / 1.014\\
Linear RGB+Audio & .475 / .620 & .610 / .823\\
Linear RGB+Olfactory & .521 / .689 & .558 / .761\\
Linear Audio+Olfactory & .590 / .764 & .683 / .898\\
Linear RGB+Audio+Olfactory & .452 / .590 & .558 / .769\\\bottomrule
\end{tabular}
\end{table}

On matched diagnostic cohorts, aligned retraining achieved visible/hidden MAE $0.417\pm0.013$/$0.456\pm0.033$. Within-recording shuffled training achieved $0.453\pm0.007$/$0.482\pm0.010$, and same-food cross-recording shuffled training achieved $0.449\pm0.005$/$0.480\pm0.006$ (mean $\pm$ sample SD across three seeds after averaging over the fixed olfactory-window assignments). All four paired recording-bootstrap intervals for shuffled-minus-aligned state error are positive (Table~\ref{tab:gas_alignment}). Food accuracy was 99.930\%, 99.960\%, and 99.943\%, respectively. Aligned olfactory inputs therefore improved state estimation after retraining while preserving category accuracy. These controls supplement the temporal-correspondence analysis in Section~\ref{sec:gas_alignment}. Table~\ref{tab:perception_results} provides the separate comparisons with ambient temperature and humidity.

\subsection{Observation Duration and Input Delay}
\begin{figure}[!htbp]
    \centering
    \includegraphics[width=\textwidth]{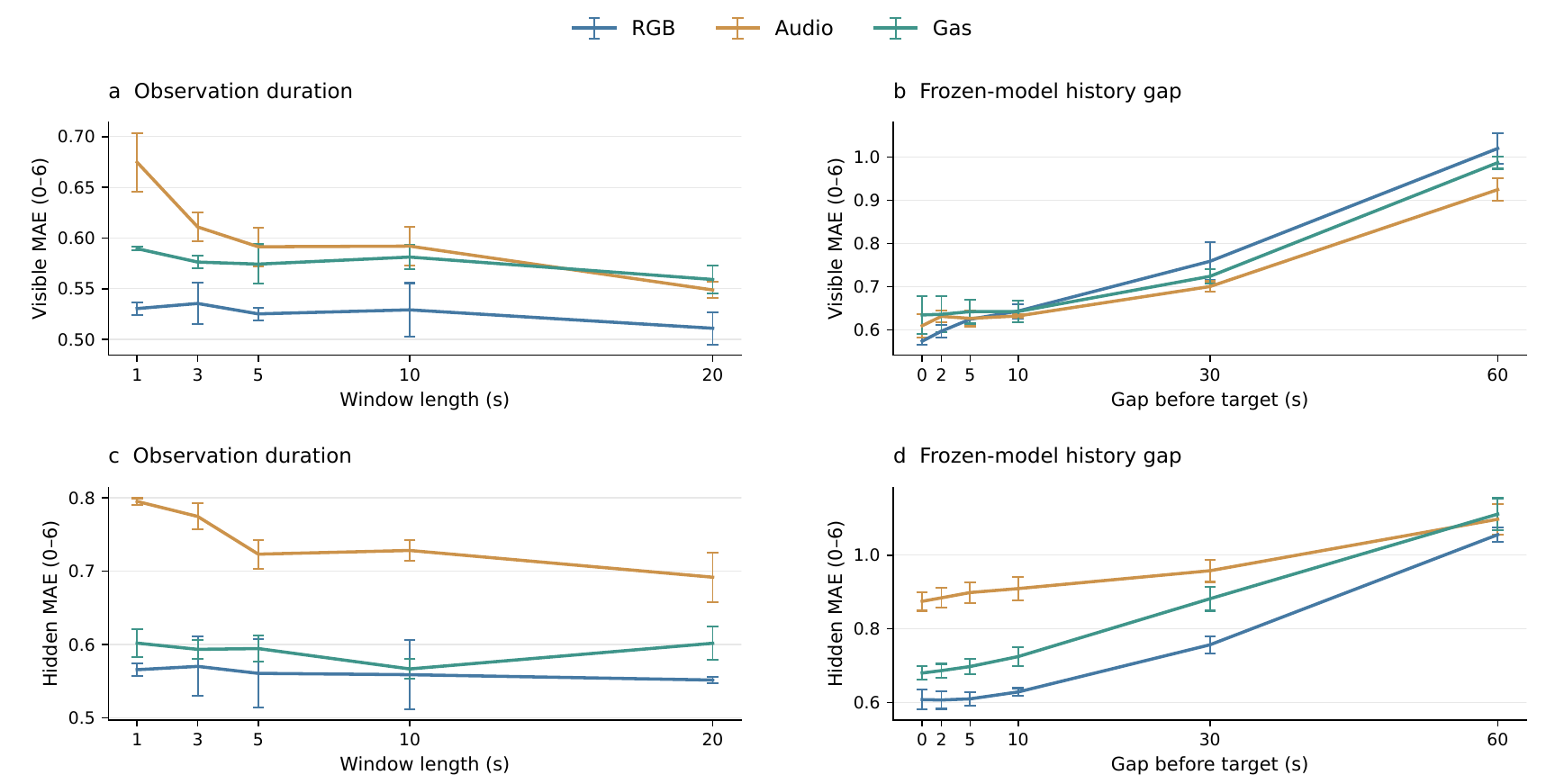}
    \caption{\textbf{Observation duration (left) and input delay (right).} Duration-specific models use matched endpoints on 49 visible-state and 23 hidden-state recordings. Delay tests shift inputs to frozen three-second models on 48/23 matched recordings. Error bars show sample SD across three training seeds.}
    \label{fig:temporal_results}
\end{figure}

Figure~\ref{fig:temporal_results} reports the observation-duration and input-delay experiments. Longer audio histories reduced mean error, while large input delays increased errors in the fixed models. These comparisons distinguish accumulating more observations up to the prediction time from relying on outdated measurements. The results support temporal models that retain useful history while remaining responsive to the current cooking state.

\subsection{Olfactory History and Surface Memory}
\label{sec:olfactory_history}

We kept RGB and audio inputs at three seconds and varied olfactory history over 3, 10, 20, and 60 seconds, with a no-olfactory control. All modalities shared the same prediction endpoint. Validation and test comparisons used matched endpoints with a full 60s olfactory history available. The test subset contained 48 visible-state and 23 hidden-state recordings. Training retained earlier endpoints with the available olfactory history. Models were selected on the matched validation subset, so the 3s results differ from Table~\ref{tab:perception_results} in both evaluation windows and model selection.

The independent-window models used the primary perception architecture. Surface-memory models extended its modality encoders with separate recurrent memories for the two physical surfaces and additionally received relative observation gaps and annotated surface roles. Both setups omitted elapsed time since food entry and GT stages. This separates the history-length experiment from the memory-across-flips comparison in Section~\ref{sec:surface_memory}, which includes elapsed time since food entry. History lengths are compared within each setup because the architectures and context inputs also differ between setups.

\begin{table*}[t]
\centering
\footnotesize
\caption{\textbf{Olfactory history with and without surface memory.} RGB and audio inputs remain at three seconds. Three-seed mean MAE appears above the gray reduction relative to the no-olfactory control within each setup. Positive reductions indicate improvement. Bold marks the largest displayed reduction per metric within each setup.}
\label{tab:olfactory_history}
\renewcommand{\arraystretch}{0.95}
\setlength{\tabcolsep}{4pt}
\begin{minipage}[t]{0.48\textwidth}
\centering\textbf{Independent windows}\par\smallskip
\noindent\begin{tabular*}{\linewidth}{@{\extracolsep{\fill}}lrr@{}}\toprule
Olfactory history & Visible MAE $\downarrow$ & Hidden MAE $\downarrow$\\\midrule
None & \shortstack[r]{0.475\\{\fontsize{7}{8}\selectfont\color{gray}0.000}} & \shortstack[r]{0.582\\{\fontsize{7}{8}\selectfont\color{gray}0.000}}\\
\midrule
3 s & \shortstack[r]{0.439\\{\fontsize{7}{8}\selectfont\color{gray}+0.036}} & \shortstack[r]{0.534\\{\fontsize{7}{8}\selectfont\color{gray}+0.048}}\\
10 s & \shortstack[r]{0.443\\{\fontsize{7}{8}\selectfont\color{gray}+0.032}} & \shortstack[r]{0.495\\{\fontsize{7}{8}\selectfont\color{gray}\textbf{+0.087}}}\\
20 s & \shortstack[r]{0.439\\{\fontsize{7}{8}\selectfont\color{gray}+0.036}} & \shortstack[r]{0.506\\{\fontsize{7}{8}\selectfont\color{gray}+0.077}}\\
60 s & \shortstack[r]{0.421\\{\fontsize{7}{8}\selectfont\color{gray}\textbf{+0.054}}} & \shortstack[r]{0.520\\{\fontsize{7}{8}\selectfont\color{gray}+0.063}}\\
\bottomrule\end{tabular*}
\end{minipage}\hfill
\begin{minipage}[t]{0.48\textwidth}
\centering\textbf{Surface memory}\par\smallskip
\noindent\begin{tabular*}{\linewidth}{@{\extracolsep{\fill}}lrr@{}}\toprule
Olfactory history & Visible MAE $\downarrow$ & Hidden MAE $\downarrow$\\\midrule
None & \shortstack[r]{0.356\\{\fontsize{7}{8}\selectfont\color{gray}0.000}} & \shortstack[r]{0.445\\{\fontsize{7}{8}\selectfont\color{gray}0.000}}\\
\midrule
3 s & \shortstack[r]{0.337\\{\fontsize{7}{8}\selectfont\color{gray}+0.019}} & \shortstack[r]{0.438\\{\fontsize{7}{8}\selectfont\color{gray}+0.007}}\\
10 s & \shortstack[r]{0.327\\{\fontsize{7}{8}\selectfont\color{gray}\textbf{+0.029}}} & \shortstack[r]{0.424\\{\fontsize{7}{8}\selectfont\color{gray}\textbf{+0.021}}}\\
20 s & \shortstack[r]{0.342\\{\fontsize{7}{8}\selectfont\color{gray}+0.014}} & \shortstack[r]{0.442\\{\fontsize{7}{8}\selectfont\color{gray}+0.003}}\\
60 s & \shortstack[r]{0.331\\{\fontsize{7}{8}\selectfont\color{gray}+0.025}} & \shortstack[r]{0.424\\{\fontsize{7}{8}\selectfont\color{gray}\textbf{+0.021}}}\\
\bottomrule\end{tabular*}
\end{minipage}
\end{table*}

Extending olfactory history from 3 to 10 seconds reduced mean hidden-state MAE in both setups (Table~\ref{tab:olfactory_history}). The lowest mean hidden-state error occurred at 10 seconds, with nearly identical errors at 10 and 60 seconds for surface memory. Independent-window models achieved their lowest visible-state error at 60 seconds. These results suggest that useful olfactory history depends on the prediction target and memory configuration.

\subsection{Complete Surface-Memory Results}
\label{sec:complete_surface_memory}
Table~\ref{tab:surface_memory_complete} supplements Table~\ref{tab:surface_memory} with the predicted-stage variants described in Section~\ref{sec:benchmark_models}. All variants use matched sensory observations, elapsed time since food entry, annotated surface visibility, and the same training and evaluation protocols. Appendix~\ref{sec:surface_memory_details} specifies their memory models and stage inputs.

\begin{table}[!htbp]
\centering
\footnotesize
\renewcommand{\arraystretch}{0.95}
\caption{\textbf{Complete memory-across-flips comparison.} Three-seed mean MAE. Hidden in between averages post-flip hidden intervals equally within each recording and excludes initial hidden periods before the first completed flip. Predicted stages use frozen No memory models. GT stages are privileged annotation inputs.}
\label{tab:surface_memory_complete}
\begin{tabular}{lrrr}\toprule
Model & Visible & Hidden & Hidden in between\\\midrule
\multicolumn{4}{l}{\textit{No stage input}}\\
No memory & 0.2865 & 0.3730 & 0.4402\\
Shared & 0.2542 & 0.3251 & 0.4268\\
Surface & 0.2492 & 0.2891 & 0.3631\\
\midrule
\multicolumn{4}{l}{\textit{Predicted stage}}\\
Last-init & 0.2883 & 0.3420 & 0.4456\\
Last-residual & 0.2798 & 0.2891 & 0.4202\\
\midrule
\multicolumn{4}{l}{\textit{With GT stage}}\\
Surface & 0.2059 & 0.2604 & 0.3073\\
Last-init & 0.2774 & 0.3574 & 0.4665\\
Last-residual & 0.2119 & 0.3484 & 0.4043\\
\bottomrule
\end{tabular}
\end{table}

With predicted stages, Last-residual reduced mean hidden-state MAE from 0.3420 to 0.2891 and mean error between flips from 0.4456 to 0.4202 relative to Last-init. Its overall hidden-state MAE matched Surface after rounding, while Surface had lower mean error between flips at 0.3631. These results support the main finding that retaining surface history improves estimation between flips under the evaluated configuration.

\subsection{Cross-Modal and Temperature Comparisons}
\begin{table}[!htbp]
    \centering
\footnotesize
\renewcommand{\arraystretch}{0.95}
\setlength{\tabcolsep}{6pt}
    \caption{\textbf{Olfactory signal reconstruction on 49 test recordings.} Standardized MAE (lower is better), mean $\pm$ SD over three seeds.}
    \label{tab:gas_reconstruction_extended}
    \label{tab:gas_reconstruction}
    \begin{tabular}{lrrr}
        \toprule
        Method & RGB & Audio & RGB+Audio \\
        \midrule
        Direct & $.370\pm.007$ & $.417\pm.006$ & $\mathbf{.340}\pm.003$ \\
        PCA & $.373\pm.006$ & $.433\pm.011$ & $.349\pm.001$ \\
        Frozen AE & $.372\pm.004$ & $.431\pm.014$ & $.341\pm.005$ \\
        Tuned AE & $.371\pm.003$ & $.425\pm.014$ & $.341\pm.005$ \\
        Masked Transformer & $.374\pm.004$ & $.432\pm.011$ & $.348\pm.011$ \\
        Diffusion & $.377\pm.005$ & $.434\pm.014$ & $.355\pm.011$ \\
        \bottomrule
    \end{tabular}
\end{table}

\begin{table}[!htbp]
    \centering
\footnotesize
\renewcommand{\arraystretch}{0.95}
\caption{\textbf{Temperature prediction.} Errors are reported in $^\circ$C. Internal temperature (left) averages two probes on ten steak recordings, with mean $\pm$ SD across three seeds. Post-flip pan-region temperature (right) includes cookware and uses 232 pairs from 23 recordings, with three-seed means for learned models. Persistence uses pre-flip thermal input.}
    \label{tab:temperature_results}
    \begin{minipage}[t]{0.49\textwidth}
        \centering
        \textbf{Internal food temperature}\par\smallskip
        \setlength{\tabcolsep}{4pt}
        \begin{tabular}{lrr}
            \toprule
            Input & MAE $\downarrow$ & RMSE $\downarrow$ \\
            \midrule
            RGB & $11.869\pm.392$ & $16.074\pm.335$ \\
            Audio & $15.078\pm.323$ & $18.721\pm.242$ \\
            Olfactory & $11.539\pm.208$ & $14.969\pm.439$ \\
            RGB+Audio & $12.116\pm.128$ & $15.930\pm.170$ \\
            RGB+Olfactory & $11.874\pm.213$ & $15.829\pm.467$ \\
            Audio+Olfactory & $11.738\pm.830$ & $14.480\pm1.087$ \\
            RGB+Audio+Olfactory & $12.056\pm.300$ & $15.712\pm.329$ \\
            \bottomrule
        \end{tabular}
    \end{minipage}\hfill
    \begin{minipage}[t]{0.49\textwidth}
        \centering
        \textbf{Post-flip pan-region temperature}\par\smallskip
        \setlength{\tabcolsep}{5pt}
        \begin{tabular}{lrr}
            \toprule
            Input / reference & MAE $\downarrow$ & RMSE $\downarrow$ \\
            \midrule
            Training mean & 30.698 & 36.703 \\
            Thermal persistence & 7.323 & 9.534 \\
            RGB & 18.055 & 24.557 \\
            Audio+Olfactory & 23.403 & 30.380 \\
            RGB+Audio+Olfactory & 11.946 & 16.364 \\
            RGB+Audio+Olfactory+Thermal & 11.307 & 15.600 \\
            \bottomrule
        \end{tabular}
    \end{minipage}
\end{table}

\begin{table}[!htbp]
    \centering
\footnotesize
\renewcommand{\arraystretch}{0.95}
\setlength{\tabcolsep}{5.5pt}
    \caption{\textbf{Hidden-surface RGB prediction.} Food-region image metrics use 244 pairs / 23 recordings. Post-flip state evaluation uses 154 pairs / 19 recordings. Entries are three-seed means for learned generators. Pixel MAE uses intensity 0--1. State MAE uses progress 0--6. Mean-state MAE averages eight diffusion predictions before error, while sample-state MAE averages individual errors. Real RGB provides an evaluator reference, and the target-fed VAE measures codec reconstruction.}
    \label{tab:hidden_rgb_results}
    \begin{tabular}{llrrrrr}
        \toprule
        Method & Input & Pixel MAE $\downarrow$ & SSIM $\uparrow$ & LPIPS $\downarrow$ & Mean-state MAE $\downarrow$ & Sample-state MAE $\downarrow$ \\
        \midrule
        Real target & Reference & --- & --- & --- & 0.723 & 0.723 \\
        Copy visible & RGB & 0.121 & 0.262 & 0.186 & 1.023 & 1.023 \\
        Target-fed VAE & Target RGB & 0.026 & 0.853 & 0.018 & 0.836 & 0.836 \\
        \midrule
        U-Net & RGB & 0.100 & 0.321 & 0.224 & 1.022 & 1.022 \\
        U-Net & Audio+Olfactory & 0.131 & 0.280 & 0.329 & 2.127 & 2.127 \\
        U-Net & RGB+Audio+Olfactory & 0.100 & 0.320 & 0.226 & 1.045 & 1.045 \\
        SD1.5+LoRA & RGB & 0.130 & 0.248 & 0.212 & 0.902 & 0.963 \\
        SD1.5+LoRA & Audio+Olfactory & 0.185 & 0.171 & 0.367 & 1.146 & 1.236 \\
        SD1.5+LoRA & RGB+Audio+Olfactory & 0.131 & 0.244 & 0.215 & 0.859 & 0.926 \\
        \bottomrule
    \end{tabular}
\end{table}

\paragraph{Olfactory signal reconstruction.}
Table~\ref{tab:gas_reconstruction_extended} reports all input combinations for olfactory reconstruction. RGB+Audio achieved lower mean error than either input alone for all six methods. Paired comparisons favored direct regression over PCA and conditional diffusion. Intervals for the autoencoder and masked-Transformer comparisons crossed zero. Direct regression therefore provides a competitive baseline for the task.

\paragraph{Internal food temperature.}
Table~\ref{tab:temperature_results} extends the internal-temperature results to all seven input combinations on the ten steak test recordings. Olfactory sensing achieved the lowest mean MAE, and Audio+Olfactory the lowest mean RMSE. All paired MAE-improvement intervals relative to RGB crossed zero, so the modality ranking remains exploratory on this subset.

\paragraph{Hidden-surface RGB appearance.}
Table~\ref{tab:hidden_rgb_results} complements image similarity with both aggregate and individual-sample state scores. With RGB+Audio+Olfactory, SD1.5+LoRA achieved individual-sample state MAE of 0.926, compared with 1.023 for copying the visible image. Averaging eight state predictions reduced its MAE to 0.859. Target-image VAE reconstruction achieved 0.836 under the same frozen evaluator, providing a separate reference for codec effects.

\paragraph{Post-flip pan-region temperature.}
On 232 matched pairs from 23 recordings, RGB+Audio+Olfactory reduced post-flip pan-region temperature MAE from 18.055\,$^\circ$C with RGB to 11.946\,$^\circ$C. The paired reduction was 6.108\,$^\circ$C, with a 95\% interval from 2.254 to 9.724. Adding pre-flip thermal observations yielded 11.307\,$^\circ$C, while retaining the pre-flip thermal value achieved the lowest error at 7.323\,$^\circ$C. Nonthermal fusion improved over RGB, and thermal persistence provided a strong reference. The target covers both food and exposed cookware after flipping.

\subsection{Fixed Qualitative Examples}
\begin{figure}[!htbp]
    \centering
    \includegraphics[width=\textwidth]{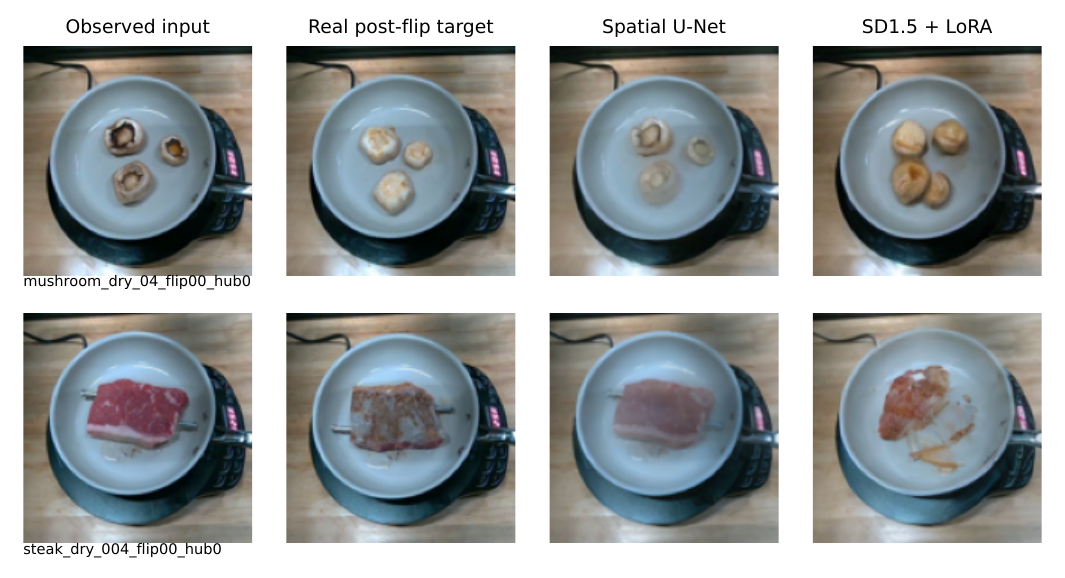}
    \caption{\textbf{Fixed hidden-surface RGB prediction examples.} Examples are from \texttt{mushroom\_dry\_04} and \texttt{steak\_dry\_004}, using the first flip and the first camera view of each recording. Both generators use RGB+Audio+Olfactory. Outputs are training seed 0, sample 0, without quality-based selection. Post-flip targets show the newly exposed surface with possible changes in position and orientation.}
    \label{fig:hidden_rgb_examples}
\end{figure}

Figure~\ref{fig:hidden_rgb_examples} shows fixed test examples. Generated images sometimes changed food count and shape, illustrating the appearance errors that complement the quantitative image and state comparisons.

\subsection{Sensor Configurations and Camera Availability}
\begin{figure}[!htbp]
    \centering
    \textbf{Matched sensor configurations}\par\smallskip
    \includegraphics[width=\textwidth]{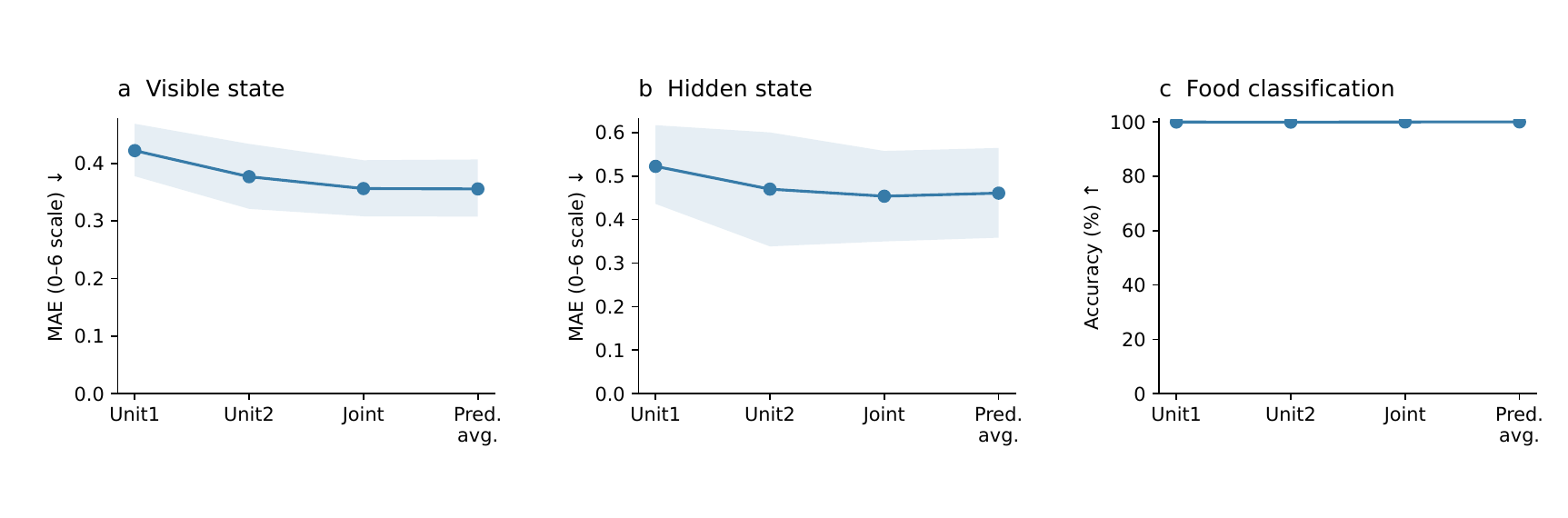}
    \par\medskip
    \textbf{Camera unavailability in the joint model}\par\smallskip
    \includegraphics[width=\textwidth]{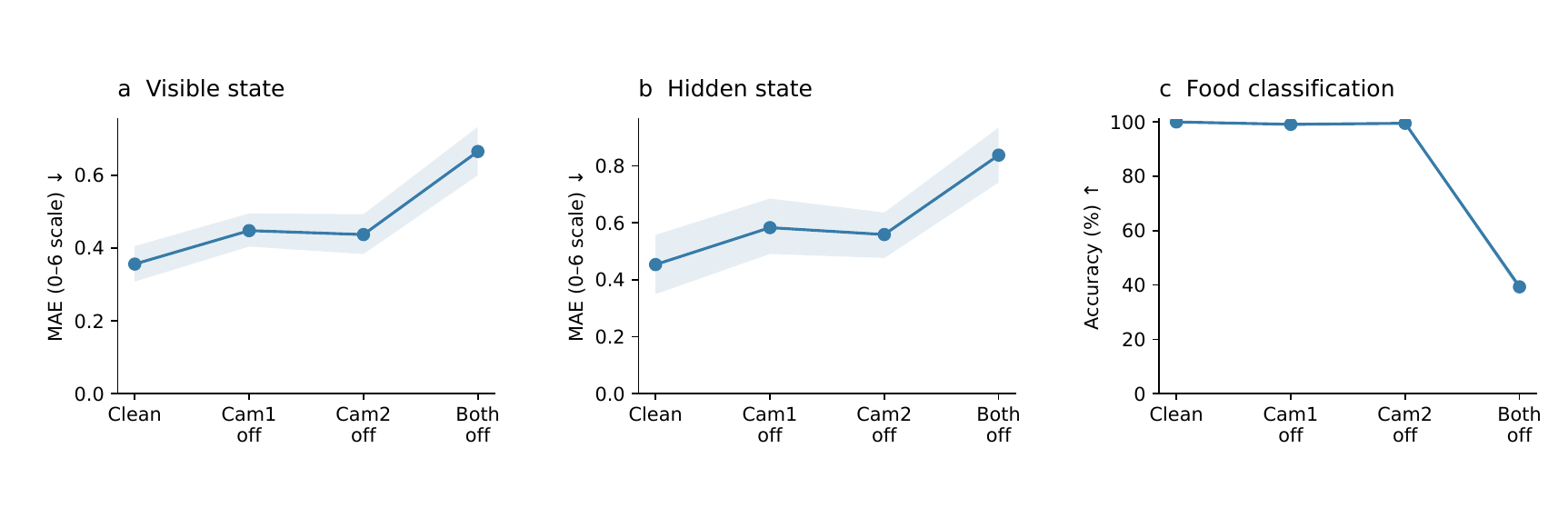}
    \caption{\textbf{Sensor configurations and camera masking.} Sensor configurations (top) and camera masking (bottom) are evaluated on matched windows from 49 recognition/visible-state and 23 hidden-state recordings. Masking retains audio and olfactory inputs. Shading shows 95\% food-stratified recording-bootstrap intervals conditional on three selected models. Aggregation follows Appendix~\ref{sec:details_benchmark_protocol}.}
    \label{fig:unit_results}
\end{figure}

\paragraph{Single- and joint-unit sensing.}
Figure~\ref{fig:unit_results} compares matched sensor configurations and camera-unavailability conditions.
On matched paired observations, joint-unit fusion achieved visible/hidden MAE of 0.356/0.454, compared with 0.422/0.522 for Unit 1 and 0.377/0.470 for Unit 2. Prediction averaging achieved similar errors of 0.356/0.461. Joint sensing therefore achieved lower mean state errors than either unit alone, while prediction averaging remained competitive.

\paragraph{Camera masking.}
In the joint-unit model, masking Camera 1, Camera 2, or both increased hidden-state MAE from 0.454 to 0.583, 0.559, and 0.838, respectively. The increase with either camera masked shows that the joint model remained sensitive to a missing view even when the other view was available. This motivates fusion methods that can adapt to changes in camera availability. Figure~\ref{fig:occlusion_results} below reports the separate test of progressive RGB-region masking.

\clearpage
\subsection{Synthetic Visual Occlusion}
\begin{figure}[h]
    \centering
    \includegraphics[width=0.95\textwidth]{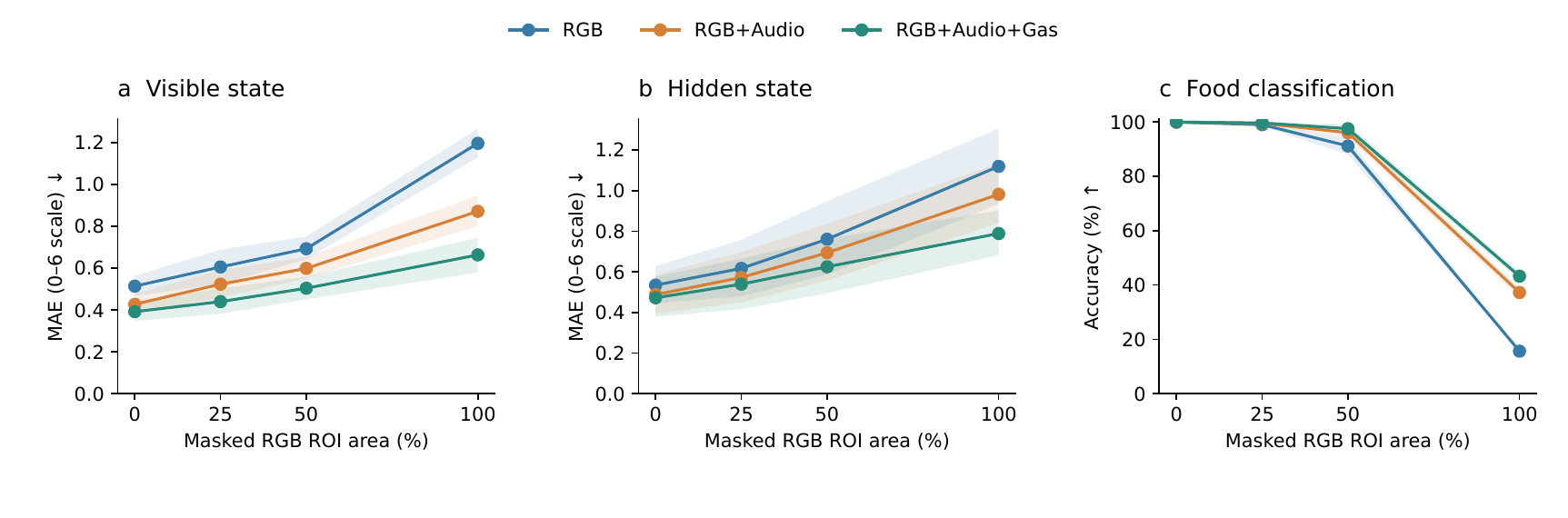}
    \caption{\textbf{Sensitivity to synthetic RGB occlusion.} Frozen clean-trained models are tested with nested masks over 0/25/50/100\% of the native circular RGB region. Audio and olfactory inputs remain available. Food/Visible use 49 recordings and Hidden 23. Shading shows 95\% food-stratified recording-bootstrap intervals over the three fixed models (5,000 draws). Each view uses one fixed mask realization.}
    \label{fig:occlusion_results}
\end{figure}

Figure~\ref{fig:occlusion_results} shows how fixed clean-trained models respond as the masked RGB area increases from 0\% to 100\%. Audio and olfactory inputs remain unchanged. Under complete masking, RGB+Audio+Olfactory achieved visible-state MAE of 0.663, compared with 1.197 for RGB alone. Nonvisual observations therefore supported state estimation when visual information was unavailable. The multimodal model's error also increased relative to unmasked inputs, identifying adaptation to degraded observations as a remaining challenge for fusion models.

\end{document}